\documentclass[10pt,twocolumn,letterpaper]{article}

\usepackage[pagenumbers]{cvpr}

\usepackage{cuted} %

\usepackage{currfile} %

\usepackage{caption} %

\usepackage{amsmath,amssymb,bm}
\usepackage{booktabs,multirow}
\usepackage{placeins}
\usepackage{stfloats}
\usepackage{graphicx}

\usepackage{pifont}

\newcommand{\R}{\mathbb{R}}
\newcommand{\E}{\mathbb{E}}
\newcommand{\Var}{\mathrm{Var}}
\newcommand{\Normal}{\mathcal{N}}
\DeclareMathOperator{\tr}{tr}
\newcommand{\nuc}[1]{\|#1\|_*}                 %
\newcommand{\fro}[1]{\|#1\|_F}                 %
\newcommand{\Jbar}{\bar{J}}                    %

\newcommand{\Method}{Weight footprints}
\newcommand{\Faces}{Faces}
\newcommand{\Signs}{Signs}
\newcommand{\Medical}{Medical}
\newcommand{\Clothing}{Clothing}
\newcommand{\Digits}{Digits}
\newcommand{\cmark}{\ding{51}}                 %
\newcommand{\xmark}{\ding{55}}                 %



\definecolor{cvprblue}{rgb}{0.21,0.49,0.74}
\usepackage[pagebackref,breaklinks,colorlinks,allcolors=cvprblue]{hyperref}

\title{Weight Footprints: Comparing Vision Networks Without Data}

\author{Fizza Rubab \qquad Ekaterina Merkurjev \qquad Arun Ross\\
Michigan State University\\
{\tt\small \{rubabfiz, merkurje, rossarun\}@msu.edu}}

\makeatletter\def\abstract{\centerline{\large\bf Abstract}\vspace*{4pt}\noindent\it\ignorespaces}\makeatother
\begin{document}
\twocolumn[{%
\renewcommand\twocolumn[1][]{#1}%
\maketitle
\vspace{-2.8em}
\begin{center}
  \captionsetup{type=figure}
  \includegraphics[width=\textwidth]{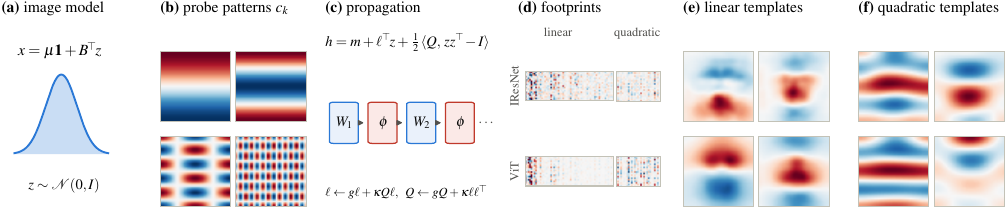}
  \captionof{figure}{\textbf{Overview.} We propose \emph{weight footprints}, a data-free, weight-only description of neural networks.
  (a) A fixed Gaussian image model assigns random amplitudes $z$ to cosine patterns whose power falls with frequency.
  (b) Shared probe patterns $c_k$ define image changes along which all networks are described.
  (c) We estimate average responses by propagating means $m$ and linear and quadratic coefficients $\ell,Q$ through the network.
  Affine updates are exact and nonlinear updates use average slopes $g$ and curvatures $\kappa$ with a moment closure.
  (d) Footprints of an IResNet and a ViT face recognizer, shown for 40 output coordinates.
  Shared columns enable comparison across architectures.
  (e, f) Image changes with the strongest linear and quadratic effects reveal each network's sensitivity.
  Red and blue indicate opposite signs.}
  \label{fig:method}
\end{center}%
\vspace{-0.8em}
}]

\begin{abstract}
Comparing different vision-based deep neural networks usually requires shared images, which may be unavailable when data are private or checkpoints are released without them.
For tasks with spatially registered inputs such as aligned faces and medical images, we propose weight footprints, data-free descriptions of how a network responds to changes of its input image.
We build a footprint as a quadratic map that best predicts the output of a network under a Gaussian model of natural-image spectra.
The coefficients of this map are the average Jacobian and curvature of the network, which we estimate in a single deterministic pass by propagating a second-order expansion through the layers, without sampling input images.
The footprints of all networks of a task are expressed along the same image changes and are therefore comparable across arbitrary architectures.
On faces, traffic signs, microscopy images, clothing and digits, footprint similarity closely follows similarity on real test images in most collections and, unlike weight-only baselines, also ranks pairs of networks within a family correctly.
Footprints also show which image changes affect each network.
We demonstrate the use of weight footprints for network interpretation, training-data provenance across multiple architectures and backdoor localization.
None of these analyses requires images or forward passes through the network.
\end{abstract}
\section{Introduction}
\label{sec:intro}

Comparing the representations of two neural networks is a basic tool for understanding what they have learned.
Such comparisons have shown that independently trained networks learn related features~\cite{li2016convergent,kornblith2019cka}, that convolutional networks and vision transformers differ systematically~\cite{raghu2021vit} and that models trained on different data can converge~\cite{huh2024platonic}.
In face recognition, they decide whether two models have compatible embeddings~\cite{shen2020bct,ijcb2026compat,rubab2026unmasking}.
Standard measures such as canonical correlation analysis (CCA)~\cite{raghu2017svcca,morcos2018pwcca}, centered kernel alignment (CKA)~\cite{kornblith2019cka}, representational similarity analysis (RSA)~\cite{kriegeskorte2008rsa} and Procrustes similarity~\cite{williams2021shape} all evaluate a pair of networks on a shared set of images.

However, these shared images may not always be available.
Further, privacy constraints can restrict access to face and medical images, while released model checkpoints often lack the corresponding training data.
The question is then whether the weights alone can reveal how networks relate.
A useful comparison should reflect the learned function despite changes in parameterization, such as permutations or rescalings of hidden units~\cite{hecht1990algebraic,dinh2017sharp,ainsworth2023rebasin}.
It should accommodate different architectures and arbitrary orientations of their output spaces, without having to train on a collection of networks.
Existing approaches address parts of this problem (\cref{tab:compare}).
However, methods such as parameter matching require compatible architectures, weight statistics often reflect architecture and training recipe~\cite{unterthiner2020predicting}, and learned weight-space encoders depend on their training zoos~\cite{navon2023dwsnet,zhou2023nfn,lim2024gmn}.
Similarly, exact functional comparison through tensor similarity~\cite{tensorsim2026} is restricted to polynomial nonlinearities.

Synthetic-input \emph{probing} offers a practical alternative, evaluating a pair of networks on the same random inputs and comparing their outputs~\cite{farmahinifarahani2023blackboxes}.
Its outputs, however, are indexed by random inputs rather than by controlled image changes and do not show which image changes a network responds to.
In other words, probing is not \emph{grounded} in the input space.
Questions such as ``Which facial regions impact a model's embedding?'', ``Which input image changes lead to similar responses in a CNN and a transformer?'' and ``Does a certain network respond unusually strongly to a small localized pattern, such as a backdoor trigger?'' require this grounding.
Recovering it from samples is costly.
It takes about $10^5$ forward passes on deep networks when network outputs are averaged, or a derivative along each image direction for every sampled image when Jacobians are averaged.
We therefore seek a description of each network by its responses to a fixed set of image changes.
We call these image changes \emph{shared image coordinates}.

We introduce \emph{weight footprints} as such a description.
Our perspective is converse to universal approximation~\cite{cybenko1989approximation,hornik1989multilayer}.
Rather than using a network to approximate a function, we ask which simple function best approximates a given network.
We first specify a Gaussian image model whose cosine components fall in power with frequency, as in natural images.
Under this model, the network has a unique best quadratic approximation in expected squared error.
Its coefficients describe average linear responses to image changes and average interactions between them.
Stein's identity~\cite{stein1981estimation} identifies these coefficients with the average Jacobian and curvature of the network.
The approximation therefore summarizes responses across the image model rather than on a single reference image.

Rather than sampling images from this model, we estimate the coefficients by propagating a second-order expansion through the computational graph (\cref{fig:method}).
This extends the ideas of statistical linearization~\cite{booton1954nonlinear,gelb1968describing} and moment propagation~\cite{wang2013fastdropout,gast2018lightweight,wu2019dvi} to coefficients expressed in shared image coordinates.
\textit{The resulting footprint is computed deterministically in one pass, without evaluating the network on any input.}

Each column of a footprint is the response to one shared image coordinate, and the same columns are used for all networks of a particular domain, such as faces.
Networks with different architectures and output dimensions can therefore be compared with Procrustes similarity~\cite{schonemann1966procrustes,williams2021shape} and each network can be inspected directly in pixels.
We focus primarily on \emph{spatially registered inputs}, such as aligned faces and centred microscopy images, where fixed image coordinates are meaningful.
Across eleven collections in five domains, similarities from our single-pass method closely follow those measured on real test images.
Within network families, where the variations go beyond random initialization, our method outperforms all weight-only baselines.
When compared with probing, weight footprints lead in three of five domains.
Their grounding in the input space also enables applications such as interpreting what each network responds to and localizing backdoor triggers, which probing does not directly support.
We demonstrate both, together with training-data provenance across architectures, as proofs of concept.
\paragraph{Contributions.}
\begin{itemize}
  \item We introduce weight footprints, data-free descriptions of network responses in shared image coordinates, given by an ideal quadratic approximation under a Gaussian image model.
  \item We propose a deterministic estimator that propagates second-order coefficients through convolutional, residual and attention layers without input evaluations.
  \item We evaluate across eleven network collections, including comparisons with weight-only and sampling methods, and show three applications of the resulting descriptions.
\end{itemize}
\section{Related work}
\label{sec:related}

\begin{table}[t]
  \centering
  \caption{\textbf{Approaches to comparing networks.}
  Weight footprints are the only approach that meets all five criteria.}
  \label{tab:compare}
  \small
  \setlength{\tabcolsep}{2.5pt}
  \newcommand{\hd}[2]{\begin{tabular}[b]{@{}c@{}}#1\\#2\end{tabular}}
  \resizebox{\linewidth}{!}{\begin{tabular}{@{}lccccc@{}}
    \toprule
    Approach & \hd{No}{data} & \hd{Compares}{function} & \hd{Any}{architecture} & \hd{No}{training} & \hd{Image-space}{description} \\
    \midrule
    Similarity on data~\cite{kornblith2019cka,williams2021shape} & \xmark & \cmark & \cmark & \cmark & \xmark \\
    Probing~\cite{farmahinifarahani2023blackboxes} & \cmark & \cmark & \cmark & \cmark & \xmark \\
    Learned probes~\cite{kahana2025probegen} & \cmark & \cmark & \cmark & \xmark & \xmark \\
    Inverted BN statistics~\cite{yin2020deepinversion} & \cmark & \cmark & \xmark & \cmark & \xmark \\
    Parameter matching~\cite{ainsworth2023rebasin,chen2023inner} & \cmark & \xmark & \xmark & \cmark & \xmark \\
    Weight statistics~\cite{unterthiner2020predicting} & \cmark & \xmark & \cmark & \cmark & \xmark \\
    Weight-space encoders~\cite{navon2023dwsnet,lim2024gmn} & \cmark & \cmark & \xmark & \xmark & \xmark \\
    Tensor similarity~\cite{tensorsim2026} & \cmark & \cmark & \xmark & \cmark & \xmark \\
    \textbf{\Method{}} & \cmark & \cmark & \cmark & \cmark & \cmark \\
    \bottomrule
  \end{tabular}}

\end{table}

\textbf{Comparison on inputs.} Most similarity measures compare the representations of two networks on shared inputs.
CCA~\cite{raghu2017svcca,morcos2018pwcca}, CKA~\cite{kornblith2019cka}, RSA~\cite{kriegeskorte2008rsa} and Procrustes shape metrics~\cite{williams2021shape} differ mainly in their invariances~\cite{ding2021grounding,klabunde2025survey}.
Model stitching~\cite{lenc2015equivariance,bansal2021stitching} and gradient comparisons~\cite{tang2020gradsim,li2021modeldiff} also require inputs, and without data these measures are applied to random inputs~\cite{farmahinifarahani2023blackboxes} or to probes learned from a labelled collection of models~\cite{kahana2025probegen}.
Data-free distillation and quantization instead synthesize inputs that match the batch-normalization statistics stored in a network~\cite{yin2020deepinversion,cai2020zeroq}.
These require batch normalization, which ViTs and MLPs lack, and an optimization per network, with inputs that are specific to the source network.

\textbf{Comparison from weights.} Comparisons from weights avoid input data but inherit the parameterization of each network.
Statistics of the weights predict accuracy~\cite{unterthiner2020predicting}, and filter subspaces compare convolutional networks of shared architecture~\cite{chen2023inner}.
Hyper-representations~\cite{schurholt2021hyperrep,schurholt2022zoo}, equivariant weight-space networks~\cite{navon2023dwsnet,zhou2023nfn} and graph metanetworks~\cite{lim2024gmn,kofinas2024graph} learn from model zoos, and permutation alignment~\cite{entezari2022role,ainsworth2023rebasin} and model-tree recovery~\cite{horwitz2025mother,yu2024lineage} require matching architectures.
Closest to our work, tensor similarity~\cite{tensorsim2026} exactly computes the expected inner product of polynomial networks under Gaussian inputs.
We extend the comparison to standard nonlinearities by estimating the first two nonconstant orders of a Gaussian expansion, while allowing arbitrary output orientations.

\textbf{Gaussian propagation.} Statistical linearization replaces each nonlinearity of a randomly driven system with its best linear gain~\cite{booton1954nonlinear,gelb1968describing}.
Moment propagation carries means and covariances through neural networks~\cite{wang2013fastdropout,hernandez2015pbp,gast2018lightweight,wright2024analytic,wu2019dvi,kuang2026exact}, and mean-field theory analyses random networks with similar recursions~\cite{poole2016exponential,schoenholz2017deep}.
These methods propagate the distribution of the output, whereas we propagate its coefficients with respect to the input, to retain responses in shared image coordinates.
Averaged input gradients also underlie saliency maps~\cite{simonyan2014saliency,smilkov2017smoothgrad}, expected gradients~\cite{erion2021expected} and the average gradient outer product~\cite{radhakrishnan2024agop}, all estimated on images.
\section{Method}
\label{sec:method}
\label{sec:gt}

Let $f\colon\R^P\to\R^d$ map an image with $P$ pixel values across all colour channels to a $d$-dimensional output, such as a face embedding or the features before a classification layer.
Given two networks $f_A$ and $f_B$, which may differ in architecture and output dimension, we seek a similarity score computed from their weights, computational graphs and stored normalization statistics alone without any data, synthetic or real.

When images are available, similarity is measured on the outputs for $N$ shared images.
Let the rows of $E_A\in\R^{N\times d_A}$ and $E_B\in\R^{N\times d_B}$ hold these outputs, with every column centred.
The two output spaces are oriented arbitrarily, so one is rotated onto the other before their agreement is measured.
This gives the normalized Procrustes similarity~\cite{schonemann1966procrustes,williams2021shape}
\begin{equation}
  \rho(A,B) = \max_{U}\frac{\langle E_A U, E_B\rangle}{\fro{E_A}\,\fro{E_B}}
  = \frac{\nuc{E_A^\top E_B}}{\fro{E_A}\,\fro{E_B}}.
  \label{eq:procrustes}
\end{equation}
Here $U$ ranges over $d_A\times d_B$ partial isometries, $\langle\cdot,\cdot\rangle$ sums elementwise products, $\fro{\cdot}$ is the Frobenius norm and $\nuc{\cdot}$ is the nuclear norm, the sum of singular values.
The score lies in $[0,1]$ and is invariant to rotations, reflections and uniform scalings of either output space.
Computed on real test images, it is the reference that footprint similarity should reproduce.

\subsection{The best quadratic approximation of a network}
\label{sec:imagemodel}
\label{sec:footprint}

To average over images without data, we specify their distribution analytically.
Our image model is
\begin{equation}
  x=\mu\mathbf{1}+B^\top z,\qquad z\sim\Normal(0,I_r),
  \label{eq:prior}
\end{equation}
a uniform grey level $\mu$ plus $r$ components with independent standard Gaussian amplitudes $z$, where $I_r$ is the $r\times r$ identity matrix.
The components, the rows of $B\in\R^{r\times P}$, are two-dimensional patterns of the discrete cosine transform (DCT).
Each pattern receives a power that falls with its frequency, $(1+a^2+b^2)^{-3/2}$ for frequencies $(a,b)$, so that samples are smooth like natural images~\cite{field1987relations,vanderschaaf1996modelling}.
We keep the $r$ strongest non-constant patterns.
We call its draws \emph{image-model samples} to distinguish them from the real test images used for evaluation.

Under this model, the network output becomes a function of the amplitudes $z$, and we seek the quadratic function of $z$ that is closest to it.
A convenient basis for such functions is given by the Hermite polynomials $1$, $z_i$ and $z_iz_j-\delta_{ij}$.
They are mutually uncorrelated under a standard Gaussian, and every square-integrable function expands in them~\cite{janzamin2015beating}.
Up to degree two, the expansion of the network reads
\begin{equation}
  f(x) = m + F_1\,z + \tfrac12\big\langle F_2,\; zz^\top - I_r\big\rangle + R(z).
  \label{eq:hermite}
\end{equation}
Here $m=\E[f(x)]$ is the mean output and $F_1\in\R^{d\times r}$ holds the linear coefficients.
The array $F_2\in\R^{d\times r\times r}$ holds the quadratic coefficients as one symmetric matrix $(F_2)_o$ per output $o$, and the bracket contracts each of them with $zz^\top-I_r$.
The remainder $R$ collects all terms of higher degree and is uncorrelated with the first three.
These three terms therefore form the quadratic map with the smallest expected squared error.
The output variance splits in the same way, into $\fro{F_1}^2$ for the linear part, $\frac12\fro{F_2}^2$ for the quadratic part and $\E\|R\|^2$ for all higher orders.
Each coefficient is the projection of the output onto its polynomial,
\begin{equation}
  F_1=\E[f(x)\,z^\top],\qquad (F_2)_o=\E\big[f_o(x)\,(zz^\top-I_r)\big].
  \label{eq:coefficients}
\end{equation}

Estimating these projections requires the outputs of the network on many image-model samples.
Stein's identity~\cite{stein1981estimation}, $\E[g(z)\,z]=\E[\nabla g(z)]$ for weakly differentiable $g$, turns them into average derivatives, which we compute from the weights in \cref{sec:propagation}.
Let $J(x)\in\R^{d\times P}$ be the network Jacobian at image $x$ and $\Jbar=\E[J(x)]$ its average under the image model.
Then
\begin{equation}
  F_1=\Jbar\,B^\top,\qquad
  (F_2)_o=\E\big[\mathrm{sym}\big(B\nabla_x f_o(x)\,z^\top\big)\big],
  \label{eq:stein}
\end{equation}
where $\mathrm{sym}(M)=(M+M^\top)/2$.
Thus, $F_1$ records the average Jacobian along the image-model components.
For twice differentiable networks,
$(F_2)_o=B\,\E[\nabla_x^2 f_o(x)]\,B^\top$
records the average Hessian along pairs of components.
For piecewise-linear networks, the Hessian vanishes almost everywhere, but gradient jumps across activation boundaries can still yield nonzero quadratic coefficients, captured by the gradient form in \cref{eq:stein}.
We therefore call $F_2$ the average curvature in both cases.
Together, $F_1$ and $F_2$ specify the linear and quadratic terms of the optimal approximation under the image model, describing average responses rather than derivatives at a single image.

\subsection{Weight footprints and their similarity}
\label{sec:description}
\label{sec:compare}

The image model determines the distribution over which responses are averaged and, consequently, how often each unit is active.
A separate set of image directions, which we call \emph{probe patterns}, determines which linear responses the footprint records.
Let the rows of $C\in\R^{q\times P}$ be $q$ fixed probe patterns $c_1,\dots,c_q$.
Column $j$ of $\Jbar C^\top$ then gives the average output change per unit displacement along $c_j$.
We use DCT patterns scaled to the amplitude spectrum of natural images, from a uniform change of brightness to fine gratings beyond the span of $B$.
The \emph{weight footprint} of a network is
\begin{equation}
  S=\big[\,\Jbar C^\top\;\big|\;w\,F_2^{(k)}/\sqrt2\,\big]\in\R^{d\times(q+k^2)},\quad
  w=\frac{\fro{\Jbar C^\top}}{\fro{\Jbar B^\top}},
  \label{eq:footprint}
\end{equation}
where row $o$ of $F_2^{(k)}$ flattens the leading $k\times k$ block of $(F_2)_o$, the quadratic coefficients of the $k$ strongest components.
The factor $w$ preserves the ratio of quadratic to linear energy that the network has under the image model, after the linear part is read along $C$ instead of $B$.

All footprints of a domain have the same columns, one per image change, and their rows index the output coordinates of one network.
A footprint thus plays the role of the output matrix in \cref{eq:procrustes}, with image changes in place of images, and we compare footprints with the same measure,
\begin{equation}
  s(A,B) = \frac{\nuc{\widehat S_A \widehat S_B^\top}}{\fro{\widehat S_A}\,\fro{\widehat S_B}},
  \label{eq:score}
\end{equation}
where $\widehat S$ is the footprint estimated in \cref{sec:propagation}.
Footprint similarity depends on each network only through its Gram matrix $G=\widehat S^\top\widehat S$.
Entry $(j,l)$ of $G$ is the inner product of the responses to image changes $j$ and $l$, so $G$ records how the network relates image changes to one another, and it is unaffected by rotations of the output space.
In terms of these matrices, $s$ equals $\tr\big(G_A^{1/2}G_BG_A^{1/2}\big)^{1/2}/\sqrt{\tr G_A\,\tr G_B}$, the fidelity that underlies the Bures--Wasserstein distance~\cite{bhatia2019bures}.
Two networks are therefore similar when they relate image changes in the same way.
For the linear part, $\widehat S_A\widehat S_B^\top=\Jbar_AC^\top C\,\Jbar_B^\top$, so the probe patterns enter only through $C^\top C$.
Every complete orthonormal set of unweighted patterns gives the same score, so only the weighting and selection of image directions matter (\cref{tab:basis}, first row).

\begin{table*}[t]
  \centering
  \caption{\textbf{Agreement with test-image similarity}, Spearman correlation over all pairs of trained networks and within families across different model zoo configurations.
  The weight-only baselines are the depth profile, spectral shape, first-layer filters and, for single-architecture zoos, parameter cosine similarity.
  Bold and underline mark the best and second best per row and measure.}
  \label{tab:main}
  \small
  \setlength{\tabcolsep}{3.1pt}
  \begin{tabular}{@{}cllrcccccccccc@{}}
    \toprule
    & & & & \multicolumn{5}{c}{All pairs} & \multicolumn{5}{c}{Within family} \\
    \cmidrule(lr){5-9}\cmidrule(l){10-14}
    & Domain & Architectures & Nets & Depth & Spectra & Filters & Params & \textbf{Ours} & Depth & Spectra & Filters & Params & \textbf{Ours} \\
    \midrule
    \multirow{3}{*}{\rotatebox[origin=c]{90}{\scriptsize Public zoos}} & Faces & IResNet, ViT, CNN, SphereNet & 25 & 0.15 & \underline{0.35} & 0.32 & -- & \textbf{0.74} & \underline{0.55} & 0.46 & 0.45 & -- & \textbf{0.78} \\
 & Clothing & CNN, two activations & 240 & 0.18 & -0.07 & 0.08 & \underline{0.21} & \textbf{0.84} & 0.26 & 0.03 & 0.18 & \underline{0.28} & \textbf{0.84} \\
 & Digits & CNN, four activations & 158 & \underline{0.29} & 0.04 & 0.26 & 0.05 & \textbf{0.75} & \underline{0.41} & 0.12 & 0.29 & 0.08 & \textbf{0.74} \\
\midrule
\multirow{4}{*}{\rotatebox[origin=c]{90}{\scriptsize Varied recipes}} & Signs & CNN, ResNet, IResNet, MLP, ViT & 69 & 0.64 & 0.40 & \underline{0.68} & -- & \textbf{0.69} & 0.11 & 0.04 & \underline{0.32} & -- & \textbf{0.63} \\
 & Clothing & CNN, ResNet, IResNet, MLP, ViT & 77 & \underline{0.48} & 0.23 & 0.46 & -- & \textbf{0.58} & 0.10 & 0.08 & \underline{0.16} & -- & \textbf{0.61} \\
 & Digits & CNN, ResNet, MLP, ViT & 60 & \underline{0.45} & 0.42 & \textbf{0.47} & -- & 0.23 & \underline{0.02} & -0.02 & -0.01 & -- & \textbf{0.48} \\
 & Medical & CNN, ResNet, MLP, ViT & 49 & 0.74 & 0.58 & \underline{0.79} & -- & \textbf{0.88} & \underline{0.23} & 0.06 & 0.12 & -- & \textbf{0.47} \\
\midrule
\multirow{4}{*}{\rotatebox[origin=c]{90}{\scriptsize Varied seeds}} & Signs & CNN, MLP, ViT & 15 & 0.81 & \textbf{0.93} & 0.47 & -- & \underline{0.83} & \multicolumn{5}{c}{\multirow{4}{*}{\emph{members differ only in their seed}}} \\
 & Medical & CNN, MLP, ViT & 15 & 0.59 & 0.57 & \underline{0.81} & -- & \textbf{0.94} & \multicolumn{5}{c}{} \\
 & Clothing & CNN, MLP, ViT & 15 & \underline{0.49} & 0.44 & 0.38 & -- & \textbf{0.85} & \multicolumn{5}{c}{} \\
 & Digits & CNN, MLP, ViT & 15 & 0.66 & 0.60 & \underline{0.79} & -- & \textbf{0.83} & \multicolumn{5}{c}{} \\
    \bottomrule
  \end{tabular}

\end{table*}

\subsection{Deterministic propagation}
\label{sec:propagation}

Rather than estimating \cref{eq:coefficients} or \cref{eq:stein} by running the network on many image-model samples, we propagate the image model through the computational graph.
Every scalar unit $i$, such as one channel at one spatial position, is a function of $z$, and we describe it by the leading terms of its own expansion,
\begin{equation}
  h_i = m_i + \ell_i^\top z + \tfrac12\big\langle Q_i,\; zz^\top-I_r\big\rangle + e_i,
  \label{eq:state}
\end{equation}
with mean $m_i$, linear coefficients $\ell_i\in\R^r$, symmetric quadratic coefficients $Q_i\in\R^{r\times r}$ and a residual $e_i$ of variance $v_i$ that is uncorrelated with the other terms, for a total variance $\sigma_i^2=\|\ell_i\|^2+\frac12\fro{Q_i}^2+v_i$.
Pixel $i$ starts exactly, with $m_i=\mu$, $\ell_i$ equal to column $i$ of $B$, $Q_i=0$ and $v_i=0$.
Convolutions, fully connected layers, average pooling, residual additions and batch normalization at inference are affine, so they map $m$, $\ell$ and $Q$ exactly, and residual variances pass through the squared weights.

At an elementwise nonlinearity $\phi$, we approximate the input $h_i$ by a Gaussian with mean $m_i$ and variance $\sigma_i^2$, which gives the unit an average slope $g_i=\E[\phi'(h_i)]$ and an average curvature $\kappa_i=\E[\phi''(h_i)]$.
For a ReLU, $g_i=\Phi(m_i/\sigma_i)$ is the probability that the unit is active and $\kappa_i=\varphi(m_i/\sigma_i)/\sigma_i$ is the density of its input at zero, with $\Phi$ and $\varphi$ the standard normal distribution function and density.
Applying Stein's identity to $\phi(h_i)$ and truncating at second order gives
\begin{equation}
  \ell_i \leftarrow g_i\,\ell_i + \kappa_i\,Q_i\,\ell_i,\qquad
  Q_i \leftarrow g_i\,Q_i + \kappa_i\,\ell_i\ell_i^\top,
  \label{eq:gate}
\end{equation}
with $m_i\leftarrow\E[\phi(h_i)]$ and the residual variance set to the remainder of $\Var[\phi(h_i)]$.
The first linear term passes the incoming response through the average slope.
The second, the \emph{gate-correlation term}, reflects that a unit is more often active along image changes for which its input bends upward, a correlation between the gate and the curvature produced by earlier layers.
For one nonlinearity after an affine map of $z$, the input is exactly Gaussian and \cref{eq:gate} is exact.
In deeper networks the Gaussian approximation is a moment closure, and we rescale the coefficients whenever they would carry more variance than $\Var[\phi(h_i)]$, a bound that every exact expansion satisfies.
The expectations are analytic for ReLU, PReLU and GELU and computed by quadrature for tanh, sigmoid and SiLU.
Max-pooling reduces to the same rule through $\max(a,b)=b+\mathrm{ReLU}(a-b)$, which extends the moments of Clark~\cite{clark1961max} to second order.
In attention, products of two units are truncated at second order, softmax is expanded around logits attenuated by their variance, and LayerNorm around the expected energy of each token (\cref{app:rules}).
The probe patterns travel as additional rows of $\ell$ with a small amplitude, which leaves the propagated statistics practically unchanged and yields $\Jbar C^\top$ at the output.
Together with the quadratic coefficients of the $k$ strongest components, they form the estimated footprint $\widehat S$, computed from the weights and stored normalization statistics without evaluating the network on any input.

The linear part has a transparent form.
For a chain of affine maps $W_1,\dots,W_L$ and elementwise nonlinearities, the exact average Jacobian is
$\Jbar=\E[W_LD_{L-1}(x)\cdots D_1(x)W_1]$.
Here, $D_l(x)$ holds the slopes of layer $l$ at image $x$.
Without the gate-correlation term, \cref{eq:gate} reduces to $\ell_i\leftarrow g_i\ell_i$, yielding
\begin{equation}
  \Jbar C^\top \approx W_L G_{L-1}W_{L-1}\cdots G_1W_1C^\top,\qquad G_l=\E[D_l].
  \label{eq:product}
\end{equation}
In this product, each hidden unit is weighted by its average slope.
For a ReLU, this is its probability of being active.
With residual connections, the product becomes a sum over paths.
Propagation thus replaces the average of a product by a product of averages, while the gate-correlation term restores the leading correlation between successive gates.
\section{Experimental setup}

\label{sec:setup}
\label{sec:zoos}

\begin{table*}[t]
  \centering
  \caption{\textbf{Ablations of the footprint} on one collection per domain of \cref{tab:main}, Spearman correlation with test-image similarity.
  Each variant is defined in \cref{sec:setup}.
  Medical families differ only in their seed.}
  \label{tab:ablation}
  \small
  \setlength{\tabcolsep}{5pt}
  \begin{tabular}{@{}lccccccccc@{}}
    \toprule
    & \multicolumn{5}{c}{All pairs} & \multicolumn{4}{c}{Within family} \\
    \cmidrule(lr){2-6}\cmidrule(l){7-10}
    Variant & \Faces & \Signs & \Medical & \Clothing & \Digits & \Faces & \Signs & \Clothing & \Digits \\
    \midrule
    Mean-image Jacobian & 0.28 & 0.23 & 0.38 & 0.60 & 0.49 & 0.24 & 0.43 & 0.60 & 0.53 \\
Identity activations & -0.09 & 0.41 & 0.88 & 0.61 & 0.68 & 0.20 & 0.44 & 0.68 & 0.66 \\
Singular values only & 0.68 & 0.30 & 0.52 & 0.57 & 0.43 & 0.65 & 0.31 & 0.48 & 0.49 \\
\midrule
Weight footprints (linear) & \textbf{0.75} & \underline{0.45} & \textbf{0.95} & \underline{0.72} & \underline{0.72} & \textbf{0.78} & \underline{0.47} & \underline{0.78} & \underline{0.71} \\
Weight footprints (quadratic) & \underline{0.74} & \textbf{0.69} & \underline{0.94} & \textbf{0.84} & \textbf{0.75} & \textbf{0.78} & \textbf{0.63} & \textbf{0.84} & \textbf{0.74} \\
    \bottomrule
  \end{tabular}

\end{table*}

\paragraph{Collections.}
We consider tasks with spatially registered inputs, namely aligned faces, centred cells and garments, and cropped traffic signs and digits.
Across these domains, we evaluate eleven task-specific collections in three zoo configurations (\cref{tab:main}).
The first comprises three public collections, namely 25 face recognizers meeting a true accept rate of 0.90 at a false accept rate of $10^{-3}$ on LFW~\cite{huang2007lfw}, the Small CNN Zoo~\cite{unterthiner2020predicting} for Fashion-MNIST~\cite{xiao2017fashion} and the USPS zoo~\cite{schurholt2022zoo}.
The CNN zoos vary hyperparameters and activations.
The second comprises four controlled collections on GTSRB~\cite{stallkamp2012gtsrb}, Fashion-MNIST, MNIST~\cite{lecun1998mnist} and TissueMNIST~\cite{yang2023medmnist}.
Each includes CNN, ResNet, MLP and ViT families, plus IResNets on GTSRB and Fashion-MNIST.
Within families, networks vary one factor, such as seed, training data, regularization or learning rate.
The third comprises four seed-only collections on the same tasks, each with CNN, MLP and ViT families.
Families group networks by architecture, or by activation in fixed-architecture zoos.
We compare face embeddings or features before classification (\cref{app:zoos}).

\paragraph{Reference and measures.}
Our reference is \emph{test-image similarity}, the Procrustes similarity $\rho$ of \cref{eq:procrustes} computed on 2000 real test images per domain, or on LFW crops for faces.
No compared method sees these images.
For every method, we report the Spearman correlation $\rho_s$ between its similarity scores and $\rho$ in two ways.
\emph{All pairs} uses every pair of trained networks.
\emph{Within family} computes the correlation separately for pairs in each family and averages the results over families.
This tests whether a method resolves differences beyond family membership.
It is omitted where families differ only in their seed.

\paragraph{Compared methods.}
We compare footprints with weight-only baselines that apply across architectures (\cref{app:baselines}). The depth profile~\cite{unterthiner2020predicting} summarizes the weight statistics of every layer over relative depth.
Spectral shape compares pooled distributions of normalized singular values, and first-layer filters compare the first-layer filters as pixel patterns with \cref{eq:procrustes}~\cite{chen2023inner}.
On single-architecture zoos, we also compare the cosine similarity of the flattened parameters.

\emph{Ablations} change one ingredient of the footprint.
The mean-image Jacobian $J(\mu\mathbf{1})C^\top$ replaces the average over images by the Jacobian at the uniform grey image $\mu\mathbf{1}$.
Identity activations propagate the image model with every nonlinearity replaced by the identity, the ungated product $G_l=I$ in \cref{eq:product}.
Singular values only compares the sorted singular values of two footprints.
Weight footprints (linear) keep only $\Jbar C^\top$, and weight footprints (quadratic) are the full footprint of \cref{eq:footprint}.

\emph{Sampling methods} run the full network on $N$ image-model samples instead of propagating.
MC-J averages the exact Jacobians of the network at the samples along the probe patterns and estimates the quadratic part with the gradient form in \cref{eq:stein}.
MC-FP projects the sampled outputs onto the Hermite polynomials as in \cref{eq:coefficients}.
Both estimate the same footprint as propagation, whereas probing compares the sampled outputs of two networks directly with \cref{eq:procrustes}~\cite{farmahinifarahani2023blackboxes}.

We use a common configuration across collections, with larger image-model and probe sets for higher-resolution faces and fewer retained quadratic components.
The image model has $\mu=0.25$, a pixel standard deviation of $0.25$ and $r=64$ components, or $r=1024$ for $112\times112$ faces, with $q=784$ or $1024$ probe patterns and $k=64$ quadratic components, or $k=16$ for faces.
\section{Results}
\label{sec:results}

\subsection{Agreement with test-image similarity}
\label{sec:main}
\begin{figure}[b]
  \centering
  \includegraphics[width=.86\linewidth]{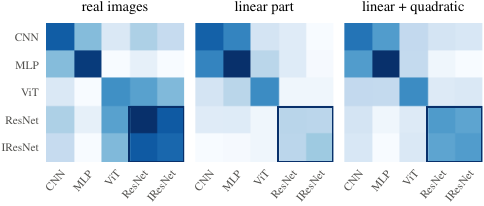}
  \caption{\textbf{Quadratic improvement.}
  Mean similarity between and within sign families, measured on test images and from the two parts of the footprint.
  The quadratic part recovers the similarity of the two residual families.}
  \label{fig:signs-lq}
\end{figure}

On the three public zoos, footprints rank pairs best both overall and within families, with correlations of 0.74--0.84 (\cref{tab:main}, intervals in \cref{fig:forest}).
This holds for face recognizers spanning architectures, and for the fixed-architecture clothing and digit zoos. No weight-only baseline exceeds 0.35 over all pairs.
Under varied training recipes, footprints lead within families in all four domains, reaching 0.47--0.63 against at most 0.32 for weight-only baselines.
Over all pairs, they also lead on signs, clothing and medical images.
Digits are the exception. First-layer filters reach 0.47 against 0.23 for footprints but fall to $-0.01$ within families, where footprints reach 0.48.
A darker image model raises all-pair agreement to 0.38, suggesting that mismatch with black-background images contributes to this gap (\cref{app:imagemodel}).
With variation restricted to random seeds, footprints lead over all pairs in three of four domains, reaching 0.83--0.94. Spectral shape performs better on signs, at 0.93 versus 0.83, showing that weight statistics can capture architectural differences when training variation is limited.
Across the seven collections with variation beyond random seeds, footprints consistently resolve differences within families, at 0.47--0.84, whereas no weight-only baseline exceeds 0.55.
The strong agreement on faces and medical images is particularly relevant to registered domains where data access may be restricted.

\begin{figure*}[t]
  \centering
  \includegraphics[width=\linewidth]{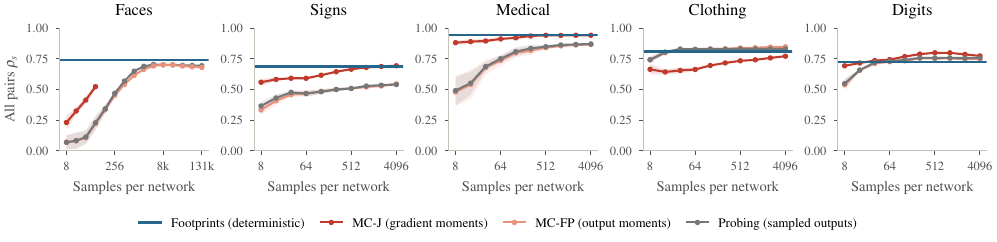}
  \caption{\textbf{Comparison with sampling methods.}
  Agreement with test-image similarity as a function of the number $N$ of samples drawn from the Gaussian image model for each network.
  MC-J and MC-FP estimate the footprint from the sampled Jacobians and outputs, and probing compares the sampled outputs directly.
  The footprint uses no samples (horizontal line).}
  \label{fig:ncurve}
\end{figure*}

\subsection{Ablations}
\label{sec:ablation}

The ablations show the importance of averaging, nonlinear gating and response directions (\cref{tab:ablation}).
The mean-image Jacobian loses agreement and vanishes entirely for 28 clothing and 12 digit networks whose ReLUs are all inactive at uniform grey.
Removing nonlinearities retains agreement in shallow networks but gives negative correlation on faces and diverges for five IResNets with a hundred layers.
Singular values alone also reduce agreement, particularly outside faces, indicating that response directions carry information beyond their magnitudes.
Curvature provides the largest gain on signs, where it accounts for a median of 54\% of retained energy and raises all-pair correlation from 0.45 to 0.69.
The quadratic part also recovers the strong similarity between ResNets and IResNets that their linear footprints miss (\cref{fig:signs-lq}).
On signs, sampled Jacobians improve with the quadratic part as well, from 0.59 to 0.69 at 4096 samples, and reach the same ranking as the full footprint (\cref{fig:ncurve-full}).
On faces, the retained quadratic components account for only 14\% of energy and provide no ranking gain.
Overall, quadratic terms improve agreement in nine of eleven collections, with losses of at most 0.01 in the other two (\cref{tab:quadshare}).

\begin{figure*}[b]
  \centering
  \includegraphics[width=\linewidth]{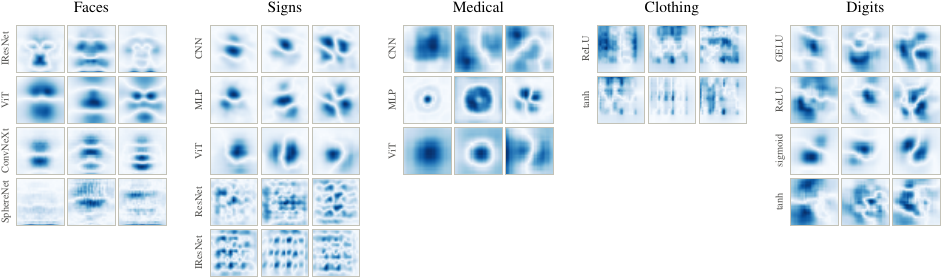}
  \caption{\textbf{Linear templates computed from weights.}
  Magnitudes of the three leading templates of one network per family, computed with each DCT pattern weighted by its amplitude $(1+a^2+b^2)^{-1/2}$, and for ViTs, averaged over patch shifts (\cref{app:constants}).}
  \label{fig:templates}
\end{figure*}

\subsection{Comparison with sampling methods}
\label{sec:sampling}
Estimating footprints by sampling involves a tradeoff between cost and noise (\cref{fig:ncurve}).
MC-J requires a directional derivative for every probe pattern and sample, making it expensive. MC-FP uses only forward passes, but its coefficient estimates remain noisy at small sample counts, particularly on faces (\cref{app:faces}).
Propagation avoids sampling, although moment closure introduces approximation error.
This error need not reduce agreement with test-image similarity. Along the image-model components, propagated linear coefficients rank face pairs at 0.76, compared with 0.69 for the largest sampled estimate, whose sampling noise is then small (\cref{app:faces}).
For an IResNet-101 face recognizer, propagation takes 17.5\,s on a V100 GPU, compared with 146\,s for 131,072 forward passes. On smaller domains, it takes 0.07--0.9\,s, while MC-J takes up to 17\,s for just 64 samples (\cref{app:cost}).

Probing uses the same Gaussian image model and, with sufficient samples, provides competitive similarity scores. On faces, its correlation plateaus at 0.70 from 4096 to 131,072 samples, below footprints at 0.74. Footprints also lead over all pairs on signs, at 0.69 versus 0.54, and medical images, at 0.94 versus 0.87.
Probing leads within sign families, at 0.73 versus 0.63, and marginally by 0.02 and 0.03 on 60-network clothing and digit subsets.
Its ranking, however, depends on the sample size. With 64 samples, probing ranks face pairs at 0.23, although two independent draws agree at 0.95 (\cref{tab:stability}). Footprints have no sampling parameter.
Given sufficient samples, probing is a practical alternative when only a similarity score is needed. Footprints, however, lead in three of five domains and also provide an explicit description of each network's responses in shared image coordinates, which can be inspected further.
\section{Applications}
\label{sec:applications}

Beyond a similarity score, a footprint provides responses
associated with specific image directions and locations. We
use this structure to inspect sensitivity, assess training-data
provenance and localize backdoor triggers. These experiments serve as proofs of concept for using this description directly, not as state-of-the-art methods for each task.

\subsection{Interpretation}
\label{sec:templates}

Footprints show which image changes a network is most sensitive to, which we call \emph{templates}.
These are the leading right singular vectors of the linear part, mapped to pixels through the probe patterns (\cref{fig:templates}).
Networks of different architectures share related templates.
Face-recognition templates emphasize the eyes, nose and mouth, and microscopy templates show a central spot surrounded by a ring, the shape of a cell.

\subsection{Training-data provenance}
\label{sec:provenance}

\begin{figure}[t]
  \centering
  \includegraphics[width=.85\linewidth]{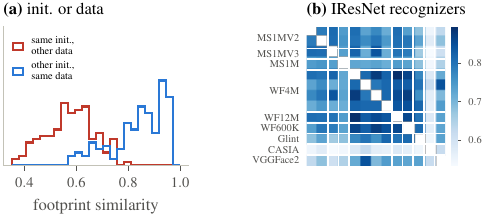}
  \caption{\textbf{Training data in the footprint.}
  (a) Footprint similarity for the same initialization on different datasets and for different initializations on the same dataset.
  (b) Footprint similarity of IResNet face recognizers, ordered by training set.}
  \label{fig:provenance}
\end{figure}

We test whether footprints reveal shared training data across initializations and architectures.
Using the medical collection's CNN, MLP and ViT, we train five seeds on each of five 28-pixel datasets, MNIST~\cite{lecun1998mnist}, Fashion-MNIST, TissueMNIST, OrganAMNIST and OCTMNIST~\cite{yang2023medmnist}.
For each architecture and seed, initialization is identical across datasets.
Mean footprint similarity is 0.84 for shared data with different initializations and 0.58 for different data with shared initialization (\cref{fig:provenance}a).
When retrieving the nearest network, footprints and the depth profile identify the correct dataset equally often with all candidates included (\cref{tab:provenance}).
Restricting candidates to other architectures reveals the advantage of footprints, which retrieve the correct dataset for 61\% of networks, compared with at most 32\% for weight-only baselines and 20\% by chance.

Public face recognizers also show evidence of shared training sources.
Among pairs of the same architecture, footprint similarity distinguishes shared sources, such as MS1M or WebFace, with an area under the ROC curve (AUC) of 0.87, versus at most 0.74 for weight-only baselines (IResNets in \cref{fig:provenance}b).
These recognizers also differ in loss and depth, so this result shows an association with the training source but does not isolate its effect.

\subsection{Backdoor localization}
\label{sec:backdoor}

\begin{figure}[t]
  \centering
  \includegraphics[width=.75\linewidth]{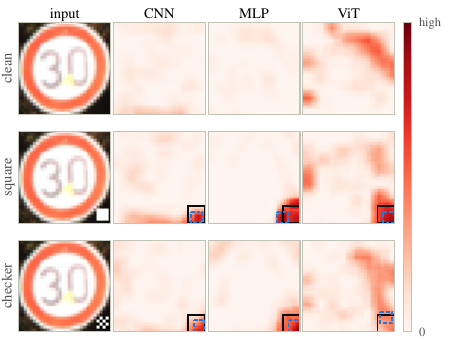}
  \caption{\textbf{Backdoor triggers in the footprint.}
  Per-pixel response of the linear part of sign networks, relative to clean networks of the same architecture.
  Solid boxes mark the trigger, and dashed boxes mark the strongest window.}
  \label{fig:backdoor}
\end{figure}

We test whether backdoor triggers produce localized sensitivity in footprints.
For the CNN, MLP and ViT of the sign and clothing collections, we poison 10\% of training images with a $4\times4$ white square or checkerboard trigger~\cite{gu2019badnets}.
We train five networks per architecture and trigger, varying the trigger corner across seeds. We map each linear footprint to pixels through the pseudo-inverse of $C^\top$ and sum squared responses over outputs.
Dividing by the mean response map of clean networks of the same architecture highlights excess sensitivity.
The strongest $4\times4$ window localizes the trigger in 22 of 30 sign networks and 23 of 30 clothing networks, compared with chance of about one in twelve (\cref{fig:backdoor}).
Its score separates backdoored from clean networks with an AUC of 0.82--0.97 (\cref{app:backdoor}).
\section{Discussion}
\label{sec:limitations}

Weight footprints offer several advantages.
They require neither data nor training on a collection of networks.
Each footprint follows from the weights in a single deterministic pass, without sampling or backward passes, and costs far less than estimating the same coefficients from sampled outputs or Jacobians.
We also observe that one image model with the same settings served all five domains without per-domain tuning.
Similarity comparisons depend on the computed function rather than on the parameterization, which lets footprints resolve differences within families where weight statistics cannot.
Above all, a footprint is a representation rather than a score.
It is computed once per network and can then be used for similarity, interpretation, provenance and backdoor localization.

These advantages also come with a few limitations.
Footprints describe responses at fixed image positions, which limits the present method to spatially registered inputs.
On ImageNet, where object positions and scales vary, the linear footprint does not track test-image similarity (\cref{app:imagenet}).
Agreement also depends on the image model, as the digit results illustrate.
Our description stops at second order, although the formulation extends to higher orders. Probing compares full outputs, which include higher-order responses, and this may explain its small lead on clothing.
Weight-only baselines can also sometimes outperform footprints over all pairs in mixed-architecture collections, despite weaker within-family results.
Finally, propagation is exact for one nonlinear layer but uses moment closure beyond it (\cref{app:audit}). In our controlled study, its accuracy is stable with width and declines gradually with depth (\cref{tab:depthwidth}).

\section{Conclusion}
\label{sec:conclusion}

We propose weight footprints, data-free descriptions of network responses in shared image coordinates, computed from the weights by propagating a second-order expansion through the network.
They track similarity on real images, resolve differences within network families and support interpretation, training-data provenance and backdoor localization.
\FloatBarrier

{
    \small
    \bibliographystyle{ieeenat_fullname}
    \bibliography{main}

@inproceedings{kornblith2019cka,
  title={Similarity of Neural Network Representations Revisited},
  author={Kornblith, Simon and Norouzi, Mohammad and Lee, Honglak and Hinton, Geoffrey},
  booktitle={International Conference on Machine Learning (ICML)},
  year={2019}
}

@inproceedings{williams2021shape,
  title={Generalized Shape Metrics on Neural Representations},
  author={Williams, Alex H. and Kunz, Erin and Kornblith, Simon and Linderman, Scott W.},
  booktitle={Advances in Neural Information Processing Systems (NeurIPS)},
  year={2021}
}

@inproceedings{raghu2017svcca,
  title={{SVCCA}: Singular Vector Canonical Correlation Analysis for Deep Learning Dynamics and Interpretability},
  author={Raghu, Maithra and Gilmer, Justin and Yosinski, Jason and Sohl-Dickstein, Jascha},
  booktitle={Advances in Neural Information Processing Systems (NeurIPS)},
  year={2017}
}

@inproceedings{morcos2018pwcca,
  title={Insights on Representational Similarity in Neural Networks with Canonical Correlation},
  author={Morcos, Ari S. and Raghu, Maithra and Bengio, Samy},
  booktitle={Advances in Neural Information Processing Systems (NeurIPS)},
  year={2018}
}

@article{kriegeskorte2008rsa,
  title={Representational Similarity Analysis -- Connecting the Branches of Systems Neuroscience},
  author={Kriegeskorte, Nikolaus and Mur, Marieke and Bandettini, Peter},
  journal={Frontiers in Systems Neuroscience},
  volume={2},
  pages={4},
  year={2008}
}

@inproceedings{li2016convergent,
  title={Convergent Learning: Do Different Neural Networks Learn the Same Representations?},
  author={Li, Yixuan and Yosinski, Jason and Clune, Jeff and Lipson, Hod and Hopcroft, John},
  booktitle={International Conference on Learning Representations (ICLR)},
  year={2016}
}

@inproceedings{ding2021grounding,
  title={Grounding Representation Similarity Through Statistical Testing},
  author={Ding, Frances and Denain, Jean-Stanislas and Steinhardt, Jacob},
  booktitle={Advances in Neural Information Processing Systems (NeurIPS)},
  year={2021}
}

@article{klabunde2025survey,
  title={Similarity of Neural Network Models: A Survey of Functional and Representational Measures},
  author={Klabunde, Max and Schumacher, Tobias and Strohmaier, Markus and Lemmerich, Florian},
  journal={ACM Computing Surveys},
  year={2025}
}

@inproceedings{lenc2015equivariance,
  title={Understanding Image Representations by Measuring Their Equivariance and Equivalence},
  author={Lenc, Karel and Vedaldi, Andrea},
  booktitle={IEEE Conference on Computer Vision and Pattern Recognition (CVPR)},
  year={2015}
}

@inproceedings{bansal2021stitching,
  title={Revisiting Model Stitching to Compare Neural Representations},
  author={Bansal, Yamini and Nakkiran, Preetum and Barak, Boaz},
  booktitle={Advances in Neural Information Processing Systems (NeurIPS)},
  year={2021}
}

@inproceedings{raghu2021vit,
  title={Do Vision Transformers See Like Convolutional Neural Networks?},
  author={Raghu, Maithra and Unterthiner, Thomas and Kornblith, Simon and Zhang, Chiyuan and Dosovitskiy, Alexey},
  booktitle={Advances in Neural Information Processing Systems (NeurIPS)},
  year={2021}
}

@inproceedings{huh2024platonic,
  title={The Platonic Representation Hypothesis},
  author={Huh, Minyoung and Cheung, Brian and Wang, Tongzhou and Isola, Phillip},
  booktitle={International Conference on Machine Learning (ICML)},
  year={2024}
}

@article{schonemann1966procrustes,
  title={A Generalized Solution of the Orthogonal {Procrustes} Problem},
  author={Sch{\"o}nemann, Peter H.},
  journal={Psychometrika},
  volume={31},
  number={1},
  pages={1--10},
  year={1966}
}

@misc{unterthiner2020predicting,
  title={Predicting Neural Network Accuracy from Weights},
  author={Unterthiner, Thomas and Keysers, Daniel and Gelly, Sylvain and Bousquet, Olivier and Tolstikhin, Ilya},
  howpublished={arXiv:2002.11448},
  year={2020}
}

@inproceedings{schurholt2021hyperrep,
  title={Self-Supervised Representation Learning on Neural Network Weights for Model Characteristic Prediction},
  author={Sch{\"u}rholt, Konstantin and Kostadinov, Dimche and Borth, Damian},
  booktitle={Advances in Neural Information Processing Systems (NeurIPS)},
  year={2021}
}

@inproceedings{schurholt2022zoo,
  title={Model Zoos: A Dataset of Diverse Populations of Neural Network Models},
  author={Sch{\"u}rholt, Konstantin and Taskiran, Diyar and Knyazev, Boris and Gir{\'o}-i-Nieto, Xavier and Borth, Damian},
  booktitle={Advances in Neural Information Processing Systems (NeurIPS) Datasets and Benchmarks Track},
  year={2022}
}

@inproceedings{navon2023dwsnet,
  title={Equivariant Architectures for Learning in Deep Weight Spaces},
  author={Navon, Aviv and Shamsian, Aviv and Achituve, Idan and Fetaya, Ethan and Chechik, Gal and Maron, Haggai},
  booktitle={International Conference on Machine Learning (ICML)},
  year={2023}
}

@inproceedings{zhou2023nfn,
  title={Permutation Equivariant Neural Functionals},
  author={Zhou, Allan and Yang, Kaien and Burns, Kaylee and Cardace, Adriano and Jiang, Yiding and Sokota, Samuel and Kolter, J. Zico and Finn, Chelsea},
  booktitle={Advances in Neural Information Processing Systems (NeurIPS)},
  year={2023}
}

@inproceedings{lim2024gmn,
  title={Graph Metanetworks for Processing Diverse Neural Architectures},
  author={Lim, Derek and Maron, Haggai and Law, Marc T. and Lorraine, Jonathan and Lucas, James},
  booktitle={International Conference on Learning Representations (ICLR)},
  year={2024}
}

@inproceedings{kofinas2024graph,
  title={Graph Neural Networks for Learning Equivariant Representations of Neural Networks},
  author={Kofinas, Miltiadis and Knyazev, Boris and Zhang, Yan and Chen, Yunlu and Burghouts, Gertjan J. and Gavves, Efstratios and Snoek, Cees G. M. and Zhang, David W.},
  booktitle={International Conference on Learning Representations (ICLR)},
  year={2024}
}

@inproceedings{entezari2022role,
  title={The Role of Permutation Invariance in Linear Mode Connectivity of Neural Networks},
  author={Entezari, Rahim and Sedghi, Hanie and Saukh, Olga and Neyshabur, Behnam},
  booktitle={International Conference on Learning Representations (ICLR)},
  year={2022}
}

@inproceedings{ainsworth2023rebasin,
  title={Git Re-Basin: Merging Models modulo Permutation Symmetries},
  author={Ainsworth, Samuel K. and Hayase, Jonathan and Srinivasa, Siddhartha},
  booktitle={International Conference on Learning Representations (ICLR)},
  year={2023}
}

@inproceedings{horwitz2025mother,
  title={On the Origin of Llamas: Model Tree Heritage Recovery},
  author={Horwitz, Eliahu and Shul, Asaf and Hoshen, Yedid},
  booktitle={International Conference on Learning Representations (ICLR)},
  year={2025}
}

@inproceedings{cai2020zeroq,
  title={{ZeroQ}: A Novel Zero Shot Quantization Framework},
  author={Cai, Yaohui and Yao, Zhewei and Dong, Zhen and Gholami, Amir and Mahoney, Michael W. and Keutzer, Kurt},
  booktitle={IEEE/CVF Conference on Computer Vision and Pattern Recognition (CVPR)},
  year={2020}
}

@inproceedings{yin2020deepinversion,
  title={Dreaming to Distill: Data-Free Knowledge Transfer via {DeepInversion}},
  author={Yin, Hongxu and Molchanov, Pavlo and Alvarez, Jose M. and Li, Zhizhong and Mallya, Arun and Hoiem, Derek and Jha, Niraj K. and Kautz, Jan},
  booktitle={IEEE/CVF Conference on Computer Vision and Pattern Recognition (CVPR)},
  year={2020}
}

@article{booton1954nonlinear,
  title={Nonlinear Control Systems with Random Inputs},
  author={Booton, Richard C.},
  journal={IRE Transactions on Circuit Theory},
  volume={1},
  number={1},
  pages={9--18},
  year={1954}
}

@book{gelb1968describing,
  title={Multiple-Input Describing Functions and Nonlinear System Design},
  author={Gelb, Arthur and Vander Velde, Wallace E.},
  publisher={McGraw-Hill},
  year={1968}
}

@inproceedings{wang2013fastdropout,
  title={Fast Dropout Training},
  author={Wang, Sida and Manning, Christopher},
  booktitle={International Conference on Machine Learning (ICML)},
  year={2013}
}

@inproceedings{hernandez2015pbp,
  title={Probabilistic Backpropagation for Scalable Learning of {Bayesian} Neural Networks},
  author={Hern{\'a}ndez-Lobato, Jos{\'e} Miguel and Adams, Ryan},
  booktitle={International Conference on Machine Learning (ICML)},
  year={2015}
}

@inproceedings{gast2018lightweight,
  title={Lightweight Probabilistic Deep Networks},
  author={Gast, Jochen and Roth, Stefan},
  booktitle={IEEE/CVF Conference on Computer Vision and Pattern Recognition (CVPR)},
  year={2018}
}

@inproceedings{wu2019dvi,
  title={Deterministic Variational Inference for Robust {Bayesian} Neural Networks},
  author={Wu, Anqi and Nowozin, Sebastian and Meeds, Edward and Turner, Richard E. and Hern{\'a}ndez-Lobato, Jos{\'e} Miguel and Gaunt, Alexander L.},
  booktitle={International Conference on Learning Representations (ICLR)},
  year={2019}
}

@inproceedings{poole2016exponential,
  title={Exponential Expressivity in Deep Neural Networks through Transient Chaos},
  author={Poole, Ben and Lahiri, Subhaneil and Raghu, Maithra and Sohl-Dickstein, Jascha and Ganguli, Surya},
  booktitle={Advances in Neural Information Processing Systems (NeurIPS)},
  year={2016}
}

@inproceedings{schoenholz2017deep,
  title={Deep Information Propagation},
  author={Schoenholz, Samuel S. and Gilmer, Justin and Ganguli, Surya and Sohl-Dickstein, Jascha},
  booktitle={International Conference on Learning Representations (ICLR)},
  year={2017}
}

@article{clark1961max,
  title={The Greatest of a Finite Set of Random Variables},
  author={Clark, Charles E.},
  journal={Operations Research},
  volume={9},
  number={2},
  pages={145--162},
  year={1961}
}

@article{stein1981estimation,
  title={Estimation of the Mean of a Multivariate Normal Distribution},
  author={Stein, Charles M.},
  journal={The Annals of Statistics},
  volume={9},
  number={6},
  pages={1135--1151},
  year={1981}
}

@inproceedings{simonyan2014saliency,
  title={Deep Inside Convolutional Networks: Visualising Image Classification Models and Saliency Maps},
  author={Simonyan, Karen and Vedaldi, Andrea and Zisserman, Andrew},
  booktitle={International Conference on Learning Representations (ICLR) Workshop},
  year={2014}
}

@misc{smilkov2017smoothgrad,
  title={{SmoothGrad}: Removing Noise by Adding Noise},
  author={Smilkov, Daniel and Thorat, Nikhil and Kim, Been and Vi{\'e}gas, Fernanda and Wattenberg, Martin},
  howpublished={arXiv:1706.03825},
  year={2017}
}

@misc{tang2020gradsim,
  title={Similarity of Neural Networks with Gradients},
  author={Tang, Shuai and Maddox, Wesley J. and Dickens, Charlie and Diethe, Tom and Damianou, Andreas},
  howpublished={arXiv:2003.11498},
  year={2020}
}

@article{field1987relations,
  title={Relations Between the Statistics of Natural Images and the Response Properties of Cortical Cells},
  author={Field, David J.},
  journal={Journal of the Optical Society of America A},
  volume={4},
  number={12},
  pages={2379--2394},
  year={1987}
}

@article{vanderschaaf1996modelling,
  title={Modelling the Power Spectra of Natural Images: Statistics and Information},
  author={van der Schaaf, A. and van Hateren, J. H.},
  journal={Vision Research},
  volume={36},
  number={17},
  pages={2759--2770},
  year={1996}
}

@inproceedings{shen2020bct,
  title={Towards Backward-Compatible Representation Learning},
  author={Shen, Yantao and Xiong, Yuanjun and Xia, Wei and Soatto, Stefano},
  booktitle={IEEE/CVF Conference on Computer Vision and Pattern Recognition (CVPR)},
  year={2020}
}

@inproceedings{ijcb2026compat,
  title={Compatibility of Face Embeddings Across Deep Neural Networks},
  author={Rubab, Fizza and Tong, Yiying and Ross, Arun},
  booktitle={IEEE International Joint Conference on Biometrics (IJCB)},
  year={2026}
}

@techreport{huang2007lfw,
  title={Labeled Faces in the Wild: A Database for Studying Face Recognition in Unconstrained Environments},
  author={Huang, Gary B. and Ramesh, Manu and Berg, Tamara and Learned-Miller, Erik},
  institution={University of Massachusetts, Amherst},
  number={07-49},
  year={2007}
}

@article{stallkamp2012gtsrb,
  title={Man vs. Computer: Benchmarking Machine Learning Algorithms for Traffic Sign Recognition},
  author={Stallkamp, Johannes and Schlipsing, Marc and Salmen, Jan and Igel, Christian},
  journal={Neural Networks},
  volume={32},
  pages={323--332},
  year={2012}
}

@misc{xiao2017fashion,
  title={{Fashion-MNIST}: A Novel Image Dataset for Benchmarking Machine Learning Algorithms},
  author={Xiao, Han and Rasul, Kashif and Vollgraf, Roland},
  howpublished={arXiv:1708.07747},
  year={2017}
}

@article{yang2023medmnist,
  title={{MedMNIST v2} -- A Large-Scale Lightweight Benchmark for {2D} and {3D} Biomedical Image Classification},
  author={Yang, Jiancheng and Shi, Rui and Wei, Donglai and Liu, Zequan and Zhao, Lin and Ke, Bilian and Pfister, Hanspeter and Ni, Bingbing},
  journal={Scientific Data},
  volume={10},
  pages={41},
  year={2023}
}

@article{lecun1998mnist,
  title={Gradient-Based Learning Applied to Document Recognition},
  author={LeCun, Yann and Bottou, L{\'e}on and Bengio, Yoshua and Haffner, Patrick},
  journal={Proceedings of the IEEE},
  volume={86},
  number={11},
  pages={2278--2324},
  year={1998}
}

@inproceedings{loshchilov2019adamw,
  title={Decoupled Weight Decay Regularization},
  author={Loshchilov, Ilya and Hutter, Frank},
  booktitle={International Conference on Learning Representations (ICLR)},
  year={2019}
}

@incollection{hecht1990algebraic,
  title={On the Algebraic Structure of Feedforward Network Weight Spaces},
  author={Hecht-Nielsen, Robert},
  booktitle={Advanced Neural Computers},
  pages={129--135},
  publisher={Elsevier},
  year={1990}
}

@inproceedings{dinh2017sharp,
  title={Sharp Minima Can Generalize for Deep Nets},
  author={Dinh, Laurent and Pascanu, Razvan and Bengio, Samy and Bengio, Yoshua},
  booktitle={International Conference on Machine Learning (ICML)},
  year={2017}
}

@misc{tensorsim2026,
  title={When Are Two Networks the Same? {Tensor} Similarity for Mechanistic Interpretability},
  author={Nissen Gonzalez, M. L. and Albuquerque, Melwina and Wroe, Laurence and Cohen, Jacob Meyer and Riggs Smith, Logan and Dooms, Thomas},
  howpublished={arXiv:2605.15183},
  year={2026}
}

@article{farmahinifarahani2023blackboxes,
  title={Black Boxes, White Noise: Similarity Detection for Neural Functions},
  author={Farmahinifarahani, Farima and Lopes, Cristina V.},
  journal={The Art, Science, and Engineering of Programming},
  volume={7},
  year={2023}
}

@inproceedings{yu2024lineage,
  title={Neural Lineage},
  author={Yu, Runpeng and Wang, Xinchao},
  booktitle={IEEE/CVF Conference on Computer Vision and Pattern Recognition (CVPR)},
  year={2024}
}

@inproceedings{kahana2025probegen,
  title={Deep Linear Probe Generators for Weight Space Learning},
  author={Kahana, Jonathan and Horwitz, Eliahu and Shuval, Imri and Hoshen, Yedid},
  booktitle={International Conference on Learning Representations (ICLR)},
  year={2025}
}

@article{bhatia2019bures,
  title={On the {Bures--Wasserstein} Distance between Positive Definite Matrices},
  author={Bhatia, Rajendra and Jain, Tanvi and Lim, Yongdo},
  journal={Expositiones Mathematicae},
  volume={37},
  number={2},
  pages={165--191},
  year={2019}
}

@article{gu2019badnets,
  title={{BadNets}: Evaluating Backdooring Attacks on Deep Neural Networks},
  author={Gu, Tianyu and Liu, Kang and Dolan-Gavitt, Brendan and Garg, Siddharth},
  journal={IEEE Access},
  volume={7},
  pages={47230--47244},
  year={2019}
}

@article{cybenko1989approximation,
  title={Approximation by Superpositions of a Sigmoidal Function},
  author={Cybenko, George},
  journal={Mathematics of Control, Signals and Systems},
  volume={2},
  number={4},
  pages={303--314},
  year={1989}
}

@article{hornik1989multilayer,
  title={Multilayer Feedforward Networks are Universal Approximators},
  author={Hornik, Kurt and Stinchcombe, Maxwell and White, Halbert},
  journal={Neural Networks},
  volume={2},
  number={5},
  pages={359--366},
  year={1989}
}

@inproceedings{rubab2026unmasking,
  title={Unmasking Face Embeddings: Reading, Rendering and Naming with Foundation Models},
  author={Rubab, Fizza and Tong, Yiying and Ross, Arun},
  booktitle={European Conference on Computer Vision Workshops (ECCVW)},
  year={2026}
}

@article{radhakrishnan2024agop,
  title={Mechanism for feature learning in neural networks and backpropagation-free machine learning models},
  author={Radhakrishnan, Adityanarayanan and Beaglehole, Daniel and Pandit, Parthe and Belkin, Mikhail},
  journal={Science},
  volume={383},
  number={6690},
  pages={1461--1467},
  year={2024}
}

@article{erion2021expected,
  title={Improving performance of deep learning models with axiomatic attribution priors and expected gradients},
  author={Erion, Gabriel and Janizek, Joseph D. and Sturmfels, Pascal and Lundberg, Scott M. and Lee, Su-In},
  journal={Nature Machine Intelligence},
  volume={3},
  pages={620--631},
  year={2021}
}

@inproceedings{chen2023inner,
  title     = {Inner Product-based Neural Network Similarity},
  author    = {Chen, Wei and Miao, Zichen and Qiu, Qiang},
  booktitle = {Advances in Neural Information Processing Systems (NeurIPS)},
  year      = {2023}
}

@misc{wright2024analytic,
  title        = {An Analytic Solution to Covariance Propagation in Neural Networks},
  author       = {Wright, Oren and Nakahira, Yorie and Moura, Jos{\'e} M. F.},
  howpublished = {arXiv:2403.16163},
  year         = {2024}
}

@inproceedings{kuang2026exact,
  title     = {Exact {G}aussian Moment Matching for Residual Networks: a Second-Order Method},
  author    = {Kuang, Simon and Lin, Xinfan},
  booktitle = {Advances in Neural Information Processing Systems (NeurIPS)},
  year      = {2026}
}

@misc{janzamin2015beating,
  title   = {Beating the Perils of Non-Convexity: Guaranteed Training of Neural Networks using Tensor Methods},
  author  = {Janzamin, Majid and Sedghi, Hanie and Anandkumar, Anima},
  howpublished = {arXiv:1506.08473},
  year    = {2015}
}

@inproceedings{li2021modeldiff,
  title     = {{ModelDiff}: Testing-Based {DNN} Similarity Comparison for Model Reuse Detection},
  author    = {Li, Yuanchun and Zhang, Ziqi and Liu, Bingyan and Yang, Ziyue and Liu, Yunxin},
  booktitle = {ACM SIGSOFT International Symposium on Software Testing and Analysis},
  year      = {2021}
}
}

\clearpage
\appendix
\crefname{appendix}{Appendix}{Appendices}\Crefname{appendix}{Appendix}{Appendices}
\crefalias{section}{appendix}\crefalias{subsection}{appendix}
\section*{Appendix}
\Cref{app:rules} lists the propagation rules for each layer type, and \cref{app:audit} checks their accuracy against sampled estimates.
\Cref{app:constants} specifies the image model and the probe patterns.
\Cref{app:zoos} describes the networks and their training, and \cref{app:baselines} defines the compared methods.
\Cref{app:results} reports additional results, including the computational cost and ImageNet.

\section{Propagation rules}
\label{app:rules}

Propagation passes the image model through the network one layer at a time.
Each unit carries the state of \cref{eq:state}, which consists of a mean, linear coefficients, quadratic coefficients and a residual variance.
Quadratic coefficients are kept only for the $k$ strongest image-model components.
Residuals are tracked through their variances alone.
Their covariances between units are dropped, and so is their dependence on the retained coefficients after a nonlinearity.
The probe patterns travel as additional linear coefficients at scale $\epsilon=10^{-3}$.
At this scale they leave the propagated means and variances practically unchanged, and they are divided by $\epsilon$ at the output.
They carry no quadratic terms.

\subsection{Affine and elementwise operations}
An affine map $h'=Wh+\beta$, with $W$ acting on the unit index, transforms the retained coefficients exactly,
\begin{equation*}
 m'=Wm+\beta,\qquad \ell'=W\ell,\qquad Q'=WQ.
\end{equation*}
Residual variances map as $v'=(W\odot W)v$, where $\odot$ is the elementwise product.
This step ignores the covariances between residuals.

Nonlinearities use the moments of a Gaussian input.
For $h\sim\Normal(m,\sigma^2)$ and $t=m/\sigma$, a ReLU has the moments
\begin{align*}
 \E[\phi(h)]&=m\Phi(t)+\sigma\varphi(t),\\
 \E[\phi(h)^2]&=(m^2+\sigma^2)\Phi(t)+m\sigma\varphi(t).
\end{align*}
Its average slope is $g=\Phi(t)$ and its average curvature is $\kappa=\varphi(t)/\sigma$, where $\Phi$ and $\varphi$ are the standard normal distribution function and density.
PReLU and ReLU6 follow from shifted and scaled versions of these expressions, and GELU has analytic Gaussian moments.
For tanh, sigmoid and SiLU, the mean, variance, average slope and average curvature are computed numerically on a fixed grid of 2001 points.

The coefficient update of \cref{eq:gate} follows from Stein's identity applied to the retained polynomial $h=m+\ell^\top z+\frac12\langle Q,zz^\top-I\rangle$.
For smooth activations,
\begin{align*}
 \E[\phi(h)z]&=\E[\phi'(h)(\ell+Qz)],\\
 \E[\phi(h)(zz^\top-I)]
 &=\E[\phi''(h)(\ell+Qz)(\ell+Qz)^\top+\phi'(h)Q],
\end{align*}
and both identities also hold in the weak sense for a ReLU.
We replace the derivative expectations by their Gaussian values $g$ and $\kappa$ and keep the terms up to second order.
This gives the updates $g\ell+\kappa Q\ell$ and $gQ+\kappa\ell\ell^\top$ of \cref{eq:gate}.
When the input is an affine function of $z$, as at the first nonlinearity, $Q=0$ and there is no residual, so both updates are exact.
Otherwise they are approximations, which we call closure rules.

The mean and total variance after the nonlinearity are the Gaussian moments above.
The updated coefficients can carry more energy $\|\ell'\|^2+\frac12\fro{Q'}^2$ than this variance allows.
In that case both are scaled down by a common factor to match it, and the remaining variance becomes the residual variance.

\subsection{Pooling and products}
Max-pooling reduces a window pairwise through $\max(a,b)=b+\mathrm{ReLU}(a-b)$.
The coefficients of the difference $a-b$ follow by subtraction, and its residual variance assumes independent residuals.
For a jointly Gaussian pair, the ReLU rule gives the exact coefficients of the maximum.
This extends the moments of Clark~\cite{clark1961max} to second order.
Larger windows apply the rule pairwise and are approximate.
For non-decreasing activations, pooling can be moved before the activation.

Attention multiplies pairs of units.
For a product $h_ah_b$ of two units, we use
\begin{align*}
 m_{ab}&=m_am_b+\ell_a^\top\ell_b+\tfrac12\langle Q_a,Q_b\rangle,\\
 \ell_{ab}&=m_a\ell_b+m_b\ell_a+Q_a\ell_b+Q_b\ell_a,\\
 Q_{ab}&=m_aQ_b+m_bQ_a+\ell_a\ell_b^\top+\ell_b\ell_a^\top.
\end{align*}
The quadratic rule drops products of two quadratic terms, and all three rules drop the residuals.
They are therefore truncations rather than the full projection of the product onto degree two.
In attention, they apply to the products of queries and keys, including the usual scaling, and to the products of attention weights and values.

\subsection{Softmax and normalization}
Let $l$ be a vector of attention logits and $l_c=l-\bar l\mathbf{1}$ its centred version, with $\bar l$ the average over keys.
We write $m_c$, $L_c$ and $Q_c$ for its mean and coefficients and $v_{c,i}$ for the total variance of logit $i$.
Each logit is attenuated by $\gamma_i=(1+0.2\,v_{c,i})^{-1/2}$, an approximation of the Gaussian expectation of the softmax.
With $s=\operatorname{softmax}(\gamma\odot m_c)$, the coefficients become
\begin{equation*}
 L'=J_s(\gamma\odot L_c),\quad
 Q'=J_s(\gamma\odot Q_c)+H_s[\gamma\odot L_c,\gamma\odot L_c].
\end{equation*}
Here $J_s$ and $H_s$ are the Jacobian and Hessian of the softmax at the attenuated mean logits.
For a vector $a$, $J_sa=s\odot(a-\langle s,a\rangle\mathbf{1})$, and $H_s$ acts on pairs of coefficient directions.

LayerNorm first centres each token over its features.
For the centred state $\tilde h$, the expected energy of a token is $\eta=\overline{\tilde m^2+\sigma^2}+\varepsilon_{\mathrm{LN}}$.
Here the bar averages over features and $\varepsilon_{\mathrm{LN}}$ is the stored stabilizer of the layer.
We expand the normalization to second order around this energy and then apply the affine scale and shift of the layer.

\section{Accuracy of propagation}
\label{app:audit}

This section compares propagated coefficients with estimates from image-model samples.
Two measures are used.
Fidelity is the Procrustes similarity of \cref{eq:score} between two estimates of the same coefficients, and it equals 1 for identical directions.
The norm ratio, used for random networks, divides the norm of the propagated coefficients by that of the sampled ones, and it equals 1 for identical magnitudes.

\subsection{Random networks}
For one elementwise nonlinearity after an affine map of the image model, \cref{eq:gate} is exact.
\Cref{tab:toy} tests this on small random networks, whose first layer is scaled up so that the nonlinearity matters.
The reference is a sampled estimate from $10^5$ samples.
Both parts agree up to sampling error for a single ReLU, tanh or GELU and also for a ReLU followed by max-pooling, a case the exactness argument does not cover.
With two stacked ReLUs, the input to the second ReLU is no longer Gaussian.
Propagation then uses moment closure and replaces this input by a Gaussian with the same mean and covariance.
The quadratic part keeps its direction closely, but its norm is larger than that of the reference.

\begin{table}[ht]
  \centering
  \caption{\textbf{Propagation versus sampled estimates} on small random networks. A linear network has no quadratic part (--).}
  \label{tab:toy}
  \small
  \setlength{\tabcolsep}{3pt}
  \resizebox{\linewidth}{!}{\begin{tabular}{@{}lcccc@{}}
    \toprule
    & \multicolumn{2}{c}{Linear part} & \multicolumn{2}{c}{Quadratic part} \\
    \cmidrule(lr){2-3}\cmidrule(l){4-5}
    Network & Fidelity & Norm ratio & Fidelity & Norm ratio \\
    \midrule
    Linear (two convolutions, pooling) & 1.000 & 1.00 & -- & -- \\
One ReLU & 1.000 & 1.00 & 0.999 & 1.00 \\
One tanh & 1.000 & 1.00 & 0.999 & 1.00 \\
One GELU & 1.000 & 1.00 & 0.998 & 1.00 \\
One ReLU and max-pooling & 1.000 & 1.00 & 0.998 & 1.00 \\
Two ReLUs (moment closure) & 0.999 & 1.00 & 0.972 & 1.24 \\
    \bottomrule
  \end{tabular}}

\end{table}

\subsection{Trained networks}
\Cref{tab:limits} turns to trained networks, namely the medical collection with varied seeds and the 60-network subsets of the public clothing and digit zoos.
Each sampled estimate uses 4096 samples and is averaged over three independent sets.
The linear part matches MC-J closely, both along the probe patterns and along the image-model components.
MC-J and MC-FP also agree with each other, which confirms that the sampled reference is reliable.
On these three domains, the quadratic part reaches a fidelity of 0.94 to 0.97.

Faces are more expensive.
MC-J needs one forward-mode derivative per pattern and sample, and faces have 1024 probe patterns and 1024 image-model components.
This limits MC-J to three sets of 64 samples, marked $^\ast$ in the table.
At this sample size, propagation agrees with MC-J at 0.80 along the probe patterns, 0.89 along the image-model components and 0.75 for the quadratic part.
MC-FP uses forward passes only and can use many more samples, up to 262,144 in \cref{app:faces}.

\begin{table}[ht]
  \centering
  \caption{\textbf{Propagation versus sampled estimates on trained networks}, median fidelity over networks. On faces, $^\ast$marks MC-J with 64 samples per set.}
  \label{tab:limits}
  \small
  \setlength{\tabcolsep}{3pt}
  \resizebox{\linewidth}{!}{\begin{tabular}{@{}lcccc@{}}
    \toprule
    Comparison & \Medical & \Clothing & \Digits & \Faces \\
    \midrule
    Linear part along probe patterns, against MC-J & 0.989 & 0.990 & 0.990 & 0.80$^\ast$ \\
Linear part along image-model components, against MC-J & 0.998 & 0.999 & 0.998 & 0.89$^\ast$ \\
Linear part along image-model components, against MC-FP & 0.994 & 0.996 & 0.995 & 0.80 \\
MC-FP against MC-J, same linear part & 0.996 & 0.997 & 0.997 & 0.85$^\ast$ \\
Quadratic part against MC-J & 0.946 & 0.966 & 0.938 & 0.75$^\ast$ \\
    \bottomrule
  \end{tabular}}

\end{table}

\subsection{Depth and width}
\Cref{tab:depthwidth} varies depth and width in a controlled way.
It trains the MLP, CNN and ViT of the clothing collection on Fashion-MNIST at several depths, with five seeds per configuration.
Width is varied for MLPs and ViTs with two layers and CNNs with four layers, below and above the default widths of 256 for MLPs, 32 for CNNs and 64 for ViTs.
The linear part is compared with the exact Jacobian averaged over 512 image-model samples.
Two independent sets of 512 samples are drawn.
Their agreement with each other, in the column Two sample sets, shows how noisy this reference is.

The linear part is nearly exact for shallow MLPs and CNNs, and its fidelity decreases gradually with depth to between 0.85 and 0.94 at eight layers.
The two sampled estimates agree with each other almost perfectly.
Width has little effect on the linear part.
Sampled quadratic coefficients remain noisy at this scale, even with 65,536 samples, so the quadratic part is tested against the references of \cref{tab:toy,tab:limits} instead.

\begin{table}[ht]
  \centering
  \caption{\textbf{Accuracy of the linear part across depth and width} for clothing networks, median fidelity of propagation to the sampled estimate (Propagation) and of two independent sampled estimates to each other (Two sample sets).}
  \label{tab:depthwidth}
  \small
  \setlength{\tabcolsep}{3pt}
  \begin{tabular}{@{}lcc@{}}
    \toprule
    Network & Propagation & Two sample sets \\
    \midrule
    MLP, 1 layer & 1.00 & 1.00 \\
MLP, 2 layers & 1.00 & 1.00 \\
MLP, 4 layers & 0.99 & 1.00 \\
MLP, 8 layers & 0.94 & 0.99 \\
\addlinespace
CNN, 2 layers & 0.97 & 1.00 \\
CNN, 4 layers & 0.94 & 0.99 \\
CNN, 6 layers & 0.92 & 0.97 \\
CNN, 8 layers & 0.88 & 0.95 \\
\addlinespace
ViT, 1 layer & 0.94 & 1.00 \\
ViT, 2 layers & 0.91 & 0.99 \\
ViT, 4 layers & 0.89 & 0.99 \\
ViT, 8 layers & 0.85 & 0.99 \\
\midrule
MLP, width 64 & 1.00 & 1.00 \\
MLP, width 1024 & 1.00 & 1.00 \\
\addlinespace
CNN, width 16 & 0.95 & 0.99 \\
CNN, width 64 & 0.92 & 0.98 \\
\addlinespace
ViT, width 32 & 0.92 & 0.99 \\
ViT, width 128 & 0.92 & 0.99 \\
    \bottomrule
  \end{tabular}

\end{table}

\subsection{Face recognizers}
\label{app:faces}
Sampled estimates converge slowly for face recognizers.
At 4096 samples, two independent MC-FP estimates of the linear part agree at a median fidelity of only 0.61 over the 35 face networks.
The face column of \cref{tab:limits} therefore reflects sampling noise as much as propagation error.

\begin{figure}[t]
  \centering
  \includegraphics[width=\linewidth]{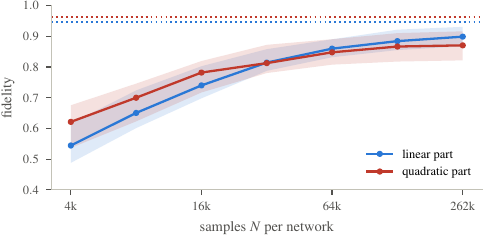}
  \caption{\textbf{Propagation versus sampled coefficients of face recognizers.} Median fidelity of propagation to MC-FP estimates from $N$ samples, with interquartile range. Dotted lines compare two disjoint halves of the samples with each other.}
  \label{fig:fidelity}
\end{figure}

To remove this noise, we use many more samples.
All face networks are evaluated on the same 262,144 image-model samples, and MC-FP estimates both parts from the first $N$ of them.
\Cref{fig:fidelity} shows the fidelity of propagation to these estimates as $N$ grows, up to about 0.9.
The dotted lines show that two disjoint halves of the samples then agree at about 0.95, so the sampled estimates are nearly free of noise.
We attribute the remaining gap to moment closure, whose error builds up over as many as a hundred layers.
This error does not lower the ranking.
With the converged sampled coefficients along the image-model components, the Spearman correlation with test-image similarity is 0.69.
With the propagated coefficients, it is 0.76.

\section{Image model and probe patterns}
\label{app:constants}

The DCT pattern with frequencies $(a,b)$ at resolution $R$ is $b_{ab}(u,v)=\alpha_a\alpha_b\cos\frac{\pi a(u+1/2)}{R}\cos\frac{\pi b(v+1/2)}{R}$, with $\alpha_0=\sqrt{1/R}$ and $\alpha_{a}=\sqrt{2/R}$ for $a>0$.
The image model uses the $r$ non-constant patterns with the largest power $(1+a^2+b^2)^{-3/2}$.
Its grey level is $\mu=0.25$ and its pixel standard deviation is $0.25$, in units in which pixel intensities lie in $[0,1]$.
Its samples are not clipped to this range.
The rank $r$ is one pattern per 12 pixels per channel, rounded to a power of two.
This gives $r=64$ at 28 and 32 pixels and $r=1024$ at 112 pixels.
For colour images, each DCT pattern is combined with the three eigenvectors of a channel covariance with correlation 0.9.
These are one luminance and two colour-opponent directions, and the power of each pattern is multiplied by the corresponding eigenvalue.

The probe patterns are the $q=1024$ DCT patterns of lowest frequency, or all 784 patterns at 28 pixels.
They are scaled to the amplitude spectrum $(1+a^2+b^2)^{-1/2}$ of natural images, with half weight on the constant pattern.
Each network applies its own input normalization within the propagation.
Faces are aligned crops of 112 pixels.
ViTs that expect another resolution receive the patterns resized bilinearly, which is a linear map.

\subsection{Templates}
Templates are the image changes to which a network responds most strongly (\cref{sec:templates}).
Let $L=\widehat{\Jbar C^\top}$ be the estimated linear part and $D$ the diagonal display weighting with $D_{jj}=\|c_j\|^{-1/2}$.
The templates are the leading right singular vectors of the pixel-space operator $T=LD^2C$, each with unit norm.
Compared with the unweighted operator $LC$, this weighting flattens the frequency spectrum.
Figures show the magnitude of each template, whose sign is arbitrary, and the channel average for colour images.

We observe that the ResNets and IResNets of the sign collection carry most of their response in the quadratic part, so their linear templates show only a weak, fine-grained residue.
For ViTs, the templates show a grid at the patch period, which is also present in sampled average Jacobians under the image model.
For display only, we remove this grid.
The linear response is reconstructed on the span of the probe patterns, averaged over translations of up to one patch width and evaluated on the probe patterns again before $T$ is formed.
Neither this averaging nor the display weighting enters any similarity score.

\section{Networks and training}
\label{app:zoos}

We evaluate eleven collections in three configurations.
Public collections use released networks.
Collections with varied recipes train several architectures and vary one training factor at a time within each family.
Collections with varied seeds train three architectures with five seeds each.
A family is a group of networks with the same architecture.
In the public clothing and digit zoos, all networks share one architecture, and families group networks with the same activation instead.
Some collections contain untrained networks as controls, and these are excluded from all correlations.

Test-image similarity uses 2000 test images per collection.
They are drawn uniformly at random without replacement from the test split with a fixed seed, and they are the same for all networks of a collection.
Faces use aligned crops of all 9164 LFW images of the 1680 people with at least two images.
The within-family measure computes one Spearman correlation per family and averages the results over families.
A family with two trained networks has a single pair and no correlation, so it does not contribute.
On faces, the within-family measure therefore averages the IResNets and the ViTs.

\subsection{Public face recognizers}
The face collection contains the 25 public recognizers that reach a true accept rate of at least 0.90 at a false accept rate of $10^{-3}$ on LFW.
Fourteen are IResNets of depth 18 to 101.
They are trained with ArcFace or AdaFace on CASIA-WebFace, VGGFace2, MS1M, MS1MV2, MS1MV3, WebFace4M, WebFace12M, WebFace600K, Glint360K and a commercial dataset.
Seven are ViTs, namely a ViT-B trained with AdaFace, two ViT-B variants with keypoint-relative position encoding (KP-RPE), a ViT-S trained with CosFace and three ViT-Ts trained with CosFace, ArcFace and AdaFace.
The KP-RPE models take facial keypoints as an additional input, and they receive the fixed five-point landmark template of the aligned crop.
The remaining four are the light CNNs ConvNeXt-nano and MobileFaceNet and two SphereNets of depth 20 and 36, which are trained with CosFace on MS1MV2.
The untrained controls are two random initializations each of IResNet-101, ViT-B, ConvNeXt-nano, MobileFaceNet and SphereNet-20.

\subsection{Public clothing and digit zoos}
The Small CNN Zoo~\cite{unterthiner2020predicting} contains CNNs with three $3\times3$ convolutions of 16 channels and stride 2, global average pooling and a linear classifier.
They are trained on Fashion-MNIST with randomly drawn activation function, optimizer, learning rate, initialization, $L_2$ regularization, dropout and fraction of training data.
We select the final checkpoints of 240 networks with test accuracy above 0.7, ten for each combination of activation, optimizer and training fraction.
Ten untrained networks serve as controls.
The USPS zoo of \citet{schurholt2022zoo} contains CNNs with three convolutions, two max-poolings and two fully connected layers.
They are trained with randomly drawn activation function, initialization, optimizer, learning rate, dropout and weight decay.
We take one network per configuration with test accuracy of at least 0.7, which gives 158 networks.
This zoo has no untrained controls.
Both zoos are used with their released weights, and our reconstruction reproduces their recorded test accuracies.

\subsection{Collections with varied recipes}
The sign collection trains five families on GTSRB crops of $32\times32$ pixels.
The CNN has $3\times3$ convolutions with 32, 64 and 64 channels, two max-poolings and a fully connected layer of 128 units with ReLU.
The ResNet-18 is the CIFAR variant with base width 32 and batch normalization.
The IResNet-18 uses the face-recognition block of batch normalization, convolution, batch normalization, PReLU, convolution and batch normalization, with a skip connection and no activation after the addition.
The MLP has fully connected layers of 256 and 128 units with tanh.
The ViT has $4\times4$ patches, width 64 and four blocks with GELU.

The reference recipe trains with AdamW~\cite{loshchilov2019adamw} at a learning rate of $10^{-3}$ and weight decay 0.05 for up to 60 epochs.
It uses random shifts, early stopping on a validation split and seed 1.
The other networks each change one factor of this recipe.
The changes are seed 2, 10\% or 30\% of the training data, 10\% label noise, weight decay 0 or 0.5, no or stronger augmentation, label smoothing 0.2, a learning rate of $3\cdot10^{-4}$ or $3\cdot10^{-3}$ and half or double width.
The checkpoints of the reference network after 20 and 40 epochs complete each family.
Networks whose test accuracy falls more than five points below the reference of their family are excluded, so that every network solves the task.
This leaves 69 trained networks.
The initializations of the two reference seeds serve as untrained controls.

The clothing collection applies the same design to Fashion-MNIST with all five architectures, which leaves 77 networks.
The digit and medical collections use MNIST and TissueMNIST with the CNN, ResNet-18, MLP and ViT.
They vary the same factors in a stronger form.
Training lasts at most 30 epochs, and label noise affects 20\% of the labels.
The stronger augmentation adds more pixel noise and erases a random square of a quarter of the image width.
The intermediate checkpoint is taken after 10 epochs.
The same exclusion rule keeps all 60 digit networks and 49 of the 60 medical networks.

\subsection{Collections with varied seeds}
These collections train the CNN, MLP and ViT of the sign collection with five seeds each on GTSRB, Fashion-MNIST, MNIST and TissueMNIST at their native resolutions of 32 and 28 pixels.
They use the optimizer, weight decay and shift augmentation of the reference recipe with early stopping, so their families differ only in initialization.
In the medical collection, the initializations serve as untrained controls.

\section{Compared methods}
\label{app:baselines}

\paragraph{Weight-only baselines.}
These baselines compare networks through statistics of their weights.
The depth profile~\cite{unterthiner2020predicting} describes each weight layer by five statistics, namely the scale, kurtosis, stable rank, spectral entropy and heavy-tail exponent of its weights.
The statistics are resampled onto 20 bins of relative depth and standardized over the collection.
Two networks are scored by the negative Euclidean distance between their profiles.
Spectral shape pools the normalized squared singular values of all layers into a 40-bin histogram of their logarithms.
Two networks are scored by the negative Jensen--Shannon divergence between their histograms.
First-layer filters treats the filters of the first layer as pixel patterns, following filter-subspace similarity~\cite{chen2023inner}.
The filters are expressed in raw pixel units and resampled onto a common $12\times12$ grid that spans 12\% of the image width, so that filters of different sizes and resolutions are compared at the same scale.
They are compared with the Procrustes similarity of \cref{eq:procrustes}.
Parameter cosine is the cosine similarity of the flattened weights.
It applies only to the public clothing and digit zoos, whose networks share one architecture.
\Cref{tab:main} reports all baselines, and the intervals of \cref{fig:forest} use the strongest baseline of each collection and measure.

\paragraph{Ablations.}
Each ablation changes one ingredient of the footprint, as defined in \cref{sec:setup}.
Singular values only scores a pair by the cosine similarity of the sorted singular values of the two footprints, with the shorter list padded by zeros.
Two ablations fail for some networks.
The mean-image Jacobian vanishes for networks whose ReLUs are all inactive at uniform grey, and identity activations diverge for deep IResNets.
Pairs that involve such a vanishing or non-finite footprint receive similarity 0.

\paragraph{Sampling methods.}
Probing evaluates both networks on the same image-model samples and applies \cref{eq:procrustes} to their centred outputs.
MC-FP estimates the coefficients of \cref{eq:coefficients} by averaging the products of the outputs with the Hermite polynomials, without fitting them by least squares.
MC-J averages the exact Jacobians along the probe patterns, or along the image-model components, for the linear part.
It estimates the quadratic part on the $k$ strongest components with the gradient form of \cref{eq:stein},
\begin{equation*}
 (\widehat F_2)_o=\frac{1}{N}\sum_{n=1}^N
 \operatorname{sym}\big((B\nabla_x f_o(x_n))z_n^\top\big),
\end{equation*}
which captures the effect of ReLU boundaries with first derivatives alone.
All three methods use nested sets of samples, so larger sample sizes reuse the samples of smaller ones.

\section{Additional results}
\label{app:results}

\Cref{app:weightonly,app:quadshare,app:probing} extend the comparisons of \cref{sec:results}, and \cref{app:provenance,app:backdoor} extend the applications of \cref{sec:applications}.
\Cref{app:sampling,app:probes,app:imagemodel} vary the sampling methods, the probe patterns and the image model.
\Cref{app:cost,app:imagenet} report the computational cost and the results on ImageNet.

\begin{figure*}[t]
  \centering
  \includegraphics[width=\linewidth]{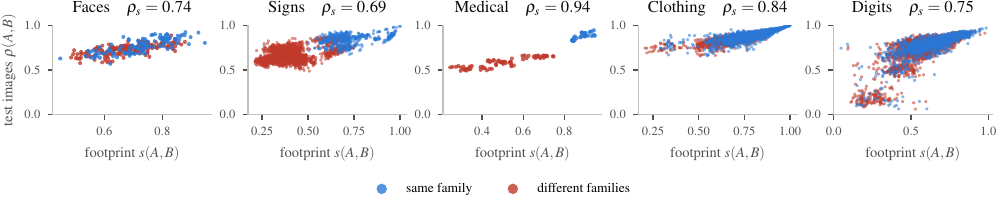}
  \caption{\textbf{Footprint similarity and test-image similarity for individual pairs} on the collections of \cref{tab:ablation}.
  Points distinguish same-family and cross-family pairs, and $\rho_s$ is the Spearman correlation over all pairs. Clothing and digits show a random subset of pairs.}
  \label{fig:scatter}
\end{figure*}

\subsection{Individual pairs and intervals}
\label{app:weightonly}
\begin{figure}[t]
  \centering
  \includegraphics[width=\linewidth]{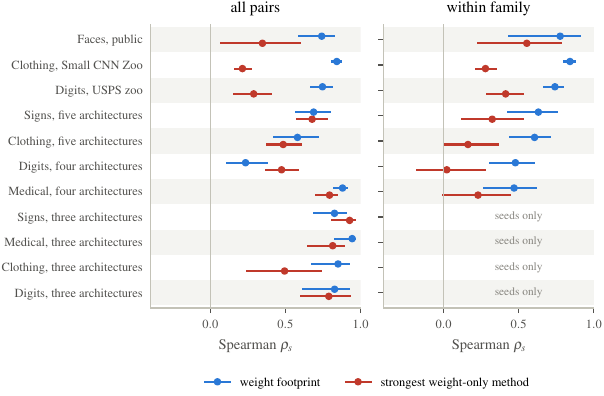}
  \caption{\textbf{Agreement with 95\% intervals over networks} for the footprint and the strongest weight-only method of each collection in \cref{tab:main}, resampling networks rather than dependent pairs.}
  \label{fig:forest}
\end{figure}

\Cref{fig:scatter} plots footprint similarity against test-image similarity for the individual pairs of the collections of \cref{tab:ablation}, one per domain.
\Cref{fig:forest} shows the 95\% intervals behind \cref{tab:main}.
They are percentile intervals over 1000 bootstrap resamples of the networks of a collection.

\subsection{Share of the quadratic part}
\label{app:quadshare}
\Cref{tab:quadshare} shows how much the quadratic part contributes.
The quadratic share is the median over networks of the share of the quadratic part in the retained energy under the image model, $\frac12\fro{F_2^{(k)}}^2$ relative to $\fro{F_1}^2+\frac12\fro{F_2^{(k)}}^2$.
The table also lists $\Delta\rho_s$, the change in Spearman correlation with test-image similarity when the quadratic part is added to the linear part, over all pairs and within families.
Over all pairs, the quadratic part improves the ranking in nine of eleven collections and lowers it by at most 0.01 in the other two.

\begin{table}[t]
  \centering
  \caption{\textbf{Share of the quadratic part and its effect on the ranking.} Share is the median fraction of the retained energy in the quadratic part, and $\Delta\rho_s$ is the change in correlation when the quadratic part is added, over all pairs and within families. The within-family change is not defined where families differ only in their seed (--).}
  \label{tab:quadshare}
  \small
  \setlength{\tabcolsep}{5pt}
  \begin{tabular}{@{}clccc@{}}
    \toprule
    & & & \multicolumn{2}{c}{$\Delta\rho_s$} \\
    \cmidrule(l){4-5}
    & Domain & Share & All & Within \\
    \midrule
    \multirow{3}{*}{\rotatebox[origin=c]{90}{\scriptsize Public zoos}} & Faces & 0.14 & -0.01 & -0.01 \\
 & Clothing & 0.19 & +0.12 & +0.06 \\
 & Digits & 0.23 & +0.03 & +0.04 \\
\midrule
\multirow{4}{*}{\rotatebox[origin=c]{90}{\scriptsize Varied recipes}} & Signs & 0.54 & +0.24 & +0.16 \\
 & Clothing & 0.40 & +0.08 & +0.08 \\
 & Digits & 0.40 & +0.04 & +0.11 \\
 & Medical & 0.56 & +0.08 & 0.00 \\
\midrule
\multirow{4}{*}{\rotatebox[origin=c]{90}{\scriptsize Varied seeds}} & Signs & 0.32 & +0.07 & -- \\
 & Medical & 0.55 & -0.01 & -- \\
 & Clothing & 0.34 & +0.02 & -- \\
 & Digits & 0.39 & +0.02 & -- \\
    \bottomrule
  \end{tabular}

\end{table}

\subsection{Probing}
\label{app:probing}
On faces, the medical collection with varied seeds and the 60-network clothing and digit subsets, \cref{tab:stability} compares the probing rankings of two independent draws of image-model samples.
The two rankings become nearly identical after a few hundred samples, so probing is not limited by sampling noise.
With few samples, however, the ranking is stable but biased.
On faces with 64 samples, two draws agree at 0.95, yet their ranking agrees with test-image similarity at only 0.23.
This bias diminishes with thousands of samples.

\begin{table}[t]
  \centering
  \caption{\textbf{Probing across draws of image-model samples.} Draws gives the agreement between the rankings of two independent draws. Test gives the agreement with test-image similarity.}
  \label{tab:stability}
  \small
  \setlength{\tabcolsep}{4pt}
  \begin{tabular}{@{}lcccccc@{}}
    \toprule
    & \multicolumn{2}{c}{$N=64$} & \multicolumn{2}{c}{$N=512$} & \multicolumn{2}{c}{$N=4096$} \\
    \cmidrule(lr){2-3}\cmidrule(lr){4-5}\cmidrule(l){6-7}
    Domain & Draws & Test & Draws & Test & Draws & Test \\
    \midrule
    Faces & 0.95 & 0.23 & 0.99 & 0.57 & 1.00 & 0.70 \\
Medical & 0.95 & 0.75 & 0.99 & 0.85 & 1.00 & 0.87 \\
Clothing & 0.97 & 0.83 & 0.99 & 0.83 & 1.00 & 0.83 \\
Digits & 0.95 & 0.73 & 0.99 & 0.76 & 1.00 & 0.76 \\
    \bottomrule
  \end{tabular}

\end{table}

\subsection{Training-data provenance}
\label{app:provenance}
\Cref{tab:provenance} compares footprints with the weight-only baselines on both provenance tests of \cref{sec:provenance}.
The first test uses the 75 networks of \cref{sec:provenance}, trained on MNIST, Fashion-MNIST, TissueMNIST with kidney cells, OrganAMNIST with abdominal CT and OCTMNIST with retinal OCT scans.
For each network, we retrieve the most similar other network and check whether it was trained on the same dataset.
The two columns differ in the candidates.
With all candidates, the retrieved network may have the same architecture.
With other architectures, it must have one of the two other architectures.
This second setting tests whether the training data can be recognized across architectures.
Chance is about 20\% in both settings.
The second test uses pairs of face recognizers with the same architecture.
Its AUC measures how well similarity separates pairs that share a training source from pairs that do not.

\begin{table}[ht]
  \centering
  \caption{\textbf{Training-data provenance from weights.} Bold and underline mark the best and second best per column.}
  \label{tab:provenance}
  \small
  \setlength{\tabcolsep}{3pt}
  \resizebox{\linewidth}{!}{\begin{tabular}{@{}lccc@{}}
    \toprule
    & \multicolumn{2}{c}{Five datasets, 75 networks} & Faces \\
    \cmidrule(lr){2-3}\cmidrule(l){4-4}
    Method & All candidates & Other architectures & AUC \\
    \midrule
    Depth profile & \textbf{0.99} & 0.28 & \underline{0.74} \\
Spectral shape & 0.97 & \underline{0.32} & 0.67 \\
First-layer filters & 0.73 & 0.23 & 0.69 \\
\midrule
Weight footprints (quadratic) & \textbf{0.99} & \textbf{0.61} & \textbf{0.87} \\
    \bottomrule
  \end{tabular}}

\end{table}

\subsection{Backdoor localization}
\label{app:backdoor}
Poisoned training images are drawn from the other classes and relabelled to class 0.
All backdoored networks reach an attack success rate of at least 0.85.

For each network, the linear part of the footprint is mapped to pixels through the pseudo-inverse of $C^\top$.
Its squared response is summed over outputs, and the resulting map is normalized to unit sum.
The map of a suspect network is divided by the mean map of the five clean networks of its architecture, and the map of a clean network by the mean of the other four.
The strongest $4\times4$ window of the log ratio over the whole image is the predicted trigger.

Two questions are evaluated.
Localization asks whether this window falls on the trigger.
A trigger counts as located when the centre of the window lies within four pixels of the centre of the trigger.
Detection asks whether the network is backdoored.
The value of the strongest window serves as the score, and the AUC measures how well it separates backdoored from clean networks.

\begin{figure}[ht]
  \centering
  \includegraphics[width=.84\linewidth]{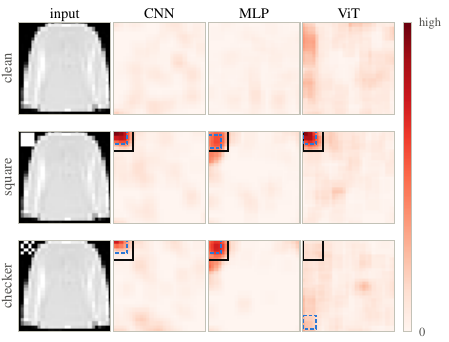}
  \caption{\textbf{Backdoor triggers in the footprints of clothing networks}, displayed as in \cref{fig:backdoor}.}
  \label{fig:backdoor-fashion}
\end{figure}

\Cref{tab:backdoor} gives both results for each domain and trigger.
The trigger is located in 22 of the 30 sign networks and 23 of the 30 clothing networks, and the detection AUC is 0.82 to 0.97.
A randomly placed window would locate the trigger with a probability of at most 1/12.
\Cref{fig:backdoor} shows the sign networks of the fourth seed, in which all six triggers are located.
\Cref{fig:backdoor-fashion} shows the clothing networks of the first seed, in which five of six are located.

\begin{table}[ht]
  \centering
  \caption{\textbf{Backdoor localization and detection relative to clean networks.} Located counts backdoored networks whose trigger is found, out of five per architecture for the CNN, MLP and ViT. The AUC compares the backdoored networks of a trigger with the clean networks.}
  \label{tab:backdoor}
  \small
  \begin{tabular}{@{}llcc@{}}
    \toprule
    Domain & Trigger & Located & Detection AUC \\
    \midrule
    Signs & Square & 12/15 & 0.97 \\
 & Checkerboard & 10/15 & 0.85 \\
\midrule
Clothing & Square & 13/15 & 0.96 \\
 & Checkerboard & 10/15 & 0.82 \\
    \bottomrule
  \end{tabular}
\end{table}

\subsection{Sampling methods}
\label{app:sampling}
\begin{figure*}[t]
  \centering
  \includegraphics[width=\linewidth]{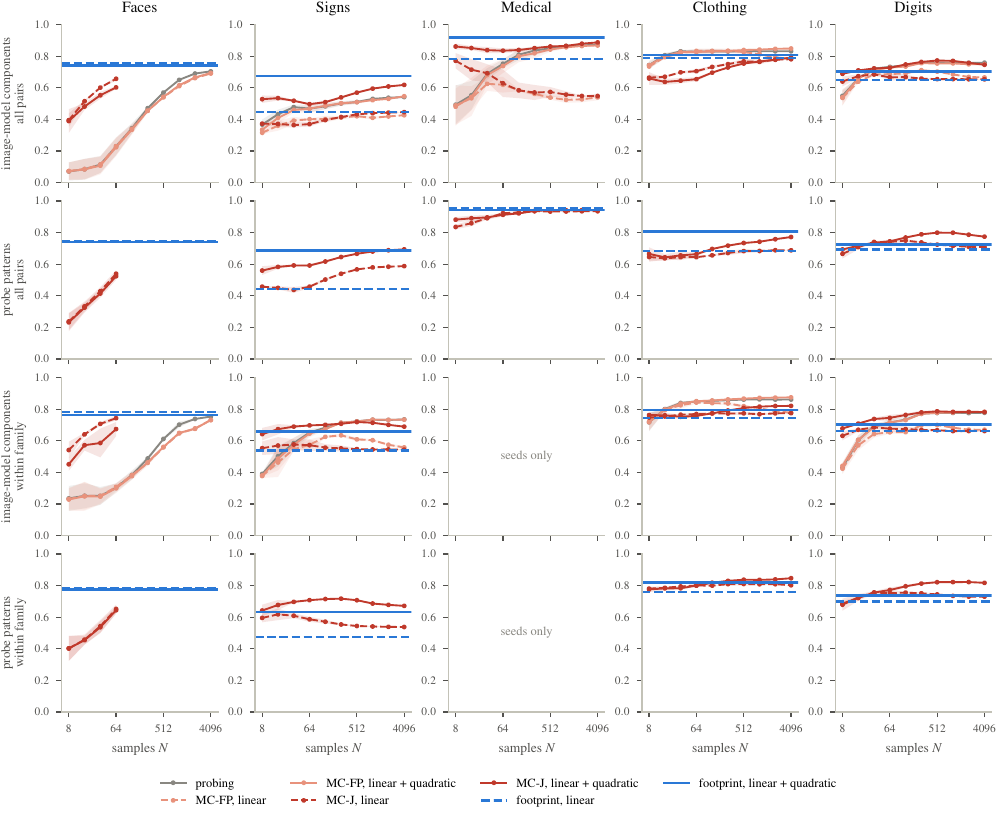}
  \caption{\textbf{Sampling methods along the image-model components and the probe patterns.} Dashed lines show the linear part alone and solid lines both parts. Probing and MC-FP use outputs only and have no curves along the probe patterns. Medical families differ only in their seed, so the within-family panels have no curves (seeds only).}
  \label{fig:ncurve-full}
\end{figure*}

\Cref{fig:ncurve-full} extends \cref{fig:ncurve} to all sampling methods and to both measures, all pairs and within family.
It reads the footprint along the image-model components, the directions that all methods can access, and along the probe patterns, the directions that the footprint uses.
The comparison of \cref{fig:ncurve} holds along both.
From outputs alone, as in MC-FP and probing, only the directions of the image-model components are accessible, so these methods have no curves along the probe patterns.
For faces, MC-J is computed up to 64 samples, for the cost reasons of \cref{tab:limits}.
As in \cref{fig:ncurve}, clothing and digits use fixed subsets of 60 networks from the public zoos, so their values differ slightly from \cref{tab:main}.

\subsection{Choice of probe patterns}
\label{app:probes}
Where the probe patterns span all pixels, the full estimated average Jacobian can be recovered from the linear part.
\Cref{tab:basis} reads it along other sets of patterns.
Every complete orthonormal basis gives the same score, whether pixels, DCT patterns, Haar wavelets or a random rotation, as \cref{sec:description} predicts.
This score is lower than with the weighted probe patterns on six of seven collections and equal on the other.
The weighting of the footprint is best or close to best on the collections with varied seeds and on the public zoo, while steeper weightings or coarser patterns rank better on the collections with varied recipes.
Principal directions of real training images, which require data, improve the ranking on only one collection.

\begin{table}[ht]
  \centering
  \caption{\textbf{White noise instead of the image model}, with the same mean and pixel variance. $^\ast$Fixed subset of 60 networks.}
  \label{tab:white}
  \small
  \setlength{\tabcolsep}{4pt}
  \resizebox{\linewidth}{!}{\begin{tabular}{@{}lcccc@{}}
    \toprule
    & \multicolumn{2}{c}{Image model} & \multicolumn{2}{c}{White noise} \\
    \cmidrule(lr){2-3}\cmidrule(l){4-5}
    Collection & Linear & Lin.\ + quad. & Linear & Lin.\ + quad. \\
    \midrule
    Medical, varied seeds & 0.95 & 0.94 & 0.96 & 0.97 \\
    Digits, varied seeds & 0.81 & 0.83 & 0.60 & 0.63 \\
    Signs, varied seeds & 0.76 & 0.83 & 0.80 & 0.80 \\
    Clothing, varied recipes & 0.50 & 0.58 & 0.29 & 0.31 \\
    Clothing, public zoo$^\ast$ & 0.68 & 0.81 & 0.65 & 0.67 \\
    \bottomrule
  \end{tabular}}

\end{table}

\begin{table*}[t]
  \centering
  \caption{\textbf{Choice of probe patterns} for the linear part. DCT patterns are weighted by $(1+a^2+b^2)^{-\beta/2}$, and the footprint uses $\beta=1$.}
  \label{tab:basis}
  \small
  \setlength{\tabcolsep}{4pt}
  \begin{tabular}{@{}lccccccc@{}}
    \toprule
    & \multicolumn{3}{c}{Varied seeds} & \multicolumn{3}{c}{Varied recipes} & Public zoo \\
    \cmidrule(lr){2-4}\cmidrule(lr){5-7}\cmidrule(l){8-8}
    Probe patterns & \Medical & \Clothing & \Digits & \Medical & \Digits & \Clothing & \Clothing \\
    \midrule
    Any orthonormal basis & 0.79 & 0.73 & 0.68 & 0.51 & 0.08 & 0.33 & 0.72 \\
DCT, $\beta=2$ & 0.84 & 0.51 & 0.60 & 0.78 & 0.49 & 0.65 & 0.57 \\
DCT, $\beta=3$ & 0.83 & 0.36 & 0.59 & 0.71 & 0.47 & 0.61 & 0.47 \\
Coarsest 16, $\beta=1$ & 0.92 & 0.70 & 0.65 & 0.81 & 0.45 & 0.72 & 0.64 \\
Coarsest 64, $\beta=1$ & 0.92 & 0.81 & 0.75 & 0.84 & 0.44 & 0.69 & 0.74 \\
Coarsest 256, $\beta=1$ & 0.93 & 0.81 & 0.75 & 0.85 & 0.43 & 0.64 & 0.69 \\
Principal directions of training images & 0.93 & 0.72 & 0.75 & 0.86 & 0.20 & 0.29 & 0.71 \\
\midrule
Probe patterns, $\beta=1$ & 0.95 & 0.83 & 0.81 & 0.80 & 0.20 & 0.50 & 0.72 \\
    \bottomrule
  \end{tabular}

\end{table*}

\subsection{Choice of image model}
\label{app:imagemodel}
\Cref{tab:white} replaces the image model by white noise with the same mean and pixel variance.
This lowers the ranking of the full footprint on four of five collections.
The digit collection with varied recipes has dark images with a mean pixel value of 0.13.
Lowering the grey level of the image model from 0.25 to 0.05 raises its agreement over all pairs from 0.23 to 0.38.

\subsection{Computational cost}
\label{app:cost}
On one GPU shared with other jobs, the complete footprint of a small network takes 0.07\,s to 0.9\,s, from a USPS network to the sign ResNet-18.
These times include both parts and all probe patterns.
This is about as much as evaluating the network on ten to forty thousand images in batches.
MC-J along all probe patterns takes up to 17\,s at 64 samples.

For an IResNet-101 face recognizer on an otherwise idle V100, propagation with $k=16$ and all 1024 probe patterns takes 17.5\,s.
Estimating the same footprint by sampling needs forward passes on 131,072 samples, which take 146\,s, so propagation is about eight times faster.
Probing with 4096 samples takes about 5\,s, but at this sample size its ranking of face recognizers still trails the footprint, 0.70 against 0.74 (\cref{tab:stability,tab:main}).

\subsection{ImageNet}
\label{app:imagenet}
On ImageNet, objects appear at arbitrary positions and scales.
There, the linear part does not rank trained networks, with a Spearman correlation of $-0.06$ over 24 public networks.
Summarizing the response map of each output by its power or amplitude spectrum, which do not change under translation, raises the correlation to at most $0.15$.

\end{document}